\documentclass{article}

\usepackage{microtype}
\usepackage{graphicx}
\usepackage{subcaption}
\usepackage{booktabs} 
\usepackage{multirow}
\usepackage{array}
\usepackage{tabularx}
\usepackage{pifont}
\usepackage[table]{xcolor}

\definecolor{oursbg}{HTML}{F1EFF9}
\definecolor{hdrbg}{HTML}{F7F8FA}
\definecolor{subgray}{HTML}{666666}
\definecolor{gainteal}{HTML}{1E7A6E}
\definecolor{warnred}{HTML}{B8332A}
\newcolumntype{x}[1]{>{\centering\arraybackslash}p{#1pt}}
\newcommand{\tablestyle}[2]{\setlength{\tabcolsep}{#1}\renewcommand{\arraystretch}{#2}\centering\footnotesize}
\newlength\savewidth

\newcommand{\cmark}{\textcolor{gainteal}{\ding{51}}}
\newcommand{\xmark}{\textcolor{subgray}{--}}

\definecolor{citecolor}{HTML}{0071BC}
\definecolor{linkcolor}{HTML}{ED1C24}
\usepackage[pagebackref=false,breaklinks=true,colorlinks,citecolor=citecolor,linkcolor=linkcolor,bookmarks=false]{hyperref}

\renewcommand{\paragraph}[1]{\vspace{1.25mm}\noindent\textbf{#1}\hspace{0.5em}}

\usepackage[preprint]{icml2027}

\usepackage{amsmath}
\usepackage{amssymb}
\usepackage{mathtools}
\usepackage{amsthm}

\usepackage[capitalize,noabbrev]{cleveref}

\theoremstyle{plain}

\theoremstyle{definition}

\theoremstyle{remark}

\usepackage[disable,textsize=tiny]{todonotes}

\icmltitlerunning{GroundedRUA: Local Physical Grounding for Long-Horizon Robot-Use Agents}

\begin{document}

\twocolumn[
  \icmltitle{GroundedRUA: Local Physical Grounding for Long-Horizon Robot-Use Agents}

  \icmlsetsymbol{equal}{*}
  \icmlsetsymbol{corresp}{\dag}

  \begin{icmlauthorlist}
    \icmlauthor{Yuanshuai Li}{equal,westlake}
    \icmlauthor{Yuping Yan}{equal,westlake}
    \icmlauthor{Yunqi Zhao}{westlake}
    \icmlauthor{Jiaqi Cheng}{westlake}
    \icmlauthor{Bingxun Guo}{westlake}
    \icmlauthor{Yaochu Jin}{corresp,westlake}
  \end{icmlauthorlist}

  \icmlaffiliation{westlake}{Trustworthy and General Artificial Intelligence Laboratory, School of Engineering, Westlake University, Hangzhou, China}
  \icmlcorrespondingauthor{\textsuperscript{\dag}Yaochu Jin}{jinyaochu@westlake.edu.cn}

  \icmlkeywords{Machine Learning, ICML, Robot-Use Agents, Embodied AI, Mobile Manipulation}

  \vskip 0.3in
]

\printAffiliationsAndNotice{\icmlEqualContribution}

\begin{abstract}
Long-horizon mobile manipulation requires sustaining physical progress across coupled actions. Existing robot-use agents close the loop over vision and controller status, but these signals alone fail to expose coupled feasibility, realized physical effects, or how local repairs disturb prior progress. Rather than perfecting every motion, reliable long-horizon robot use requires grounding this closed loop in physical execution so recovery targets the missing physical effect. We introduce GroundedRUA, which equips a frozen foundation model with lightweight, deterministic physical computation derived solely from onboard observations and local robot state, without policy training, privileged state, persistent world modeling, or scripted recovery. It integrates three composable capabilities: feasibility grounding verifies coupled reachability before acting, deviation diagnosis explains stalled motions and flags uncertain grasps after acting, and progress continuity safeguards stability and prior outcomes across steps. Driven by a single frozen GPT-6.2-Sol model across 300 BEHAVIOR-1K episodes spanning all 100 tasks, GroundedRUA achieves a 70.7\% success rate and a 0.809 mean progress score, reaching 78.0\% Pass@2 and 0.872 mean progress with a second independent rollout, while outperforming prior generalist robot-use agents by 21.0 percentage points at matched reasoning effort. Controlled ablations at matched inference cost show that removing action-level grounding and progress continuity drops 20-task completion from 75.0\% to 30.0\% while tripling stalled arm motions and triggering sustained navigation stalls, and the same local framework transfers directly to physical wheeled dual-arm robots.
\end{abstract}

\section{Introduction}
\label{sec:intro}

\begin{figure*}[t]
  \centering
  \includegraphics[width=\textwidth]{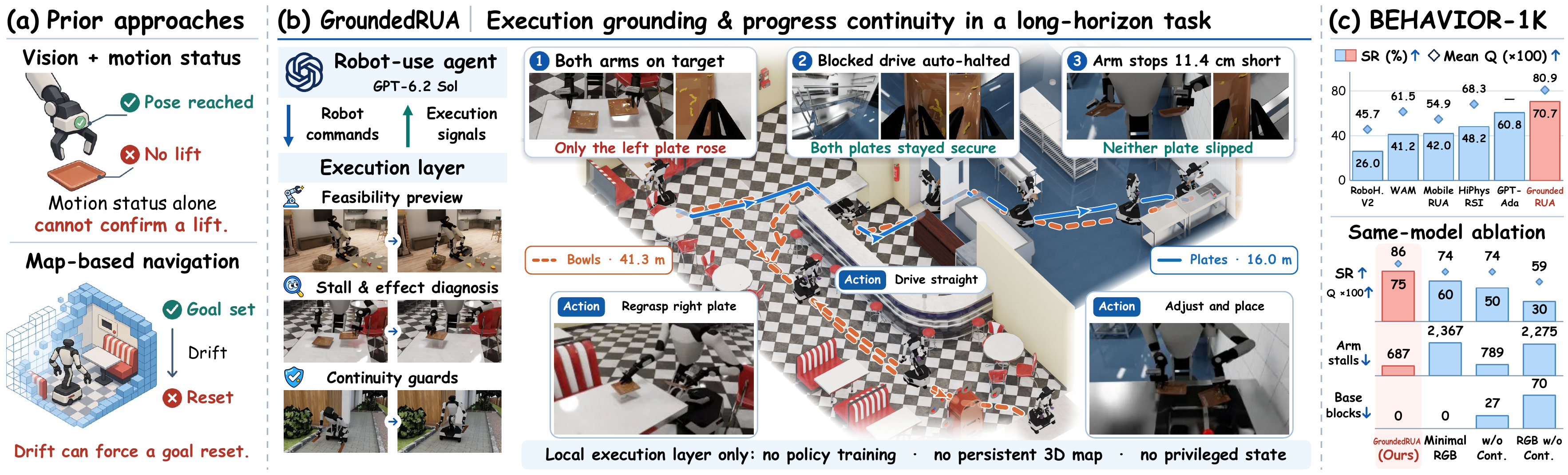}
  \caption{\textbf{GroundedRUA uses local kinematics and controller safeguards to preserve progress.} (a)~Prior status-only and map-based loops break when motion arrival diverges from physical effects or global map drift invalidates saved goals. (b)~On BEHAVIOR-1K task T85, GroundedRUA grounds a frozen model in local physical computation and continuity guards without policy training or a persistent 3D map. After searching 41.3\,m on Trip~1 (dashed orange), the robot returns on Trip~2 along a 16.0\,m route (solid blue), where three insets illustrate effect-aligned recovery and progress protection: (1)~both arms reach their targets, but only the left plate rises, so the agent regrasps only the right plate; (2)~when a diagonal drive is blocked, the controller automatically halts the base and maintains both grasps before the agent reroutes straight ahead; (3)~at the sink, inverse kinematics confirms feasibility while the right arm stalls 11.4\,cm short, and both plates remain held so the agent adjusts its reach and places them without regrasping. (c)~100-task BEHAVIOR-1K comparison across reported splits (Section~\ref{sec:exp-main}; dash indicates unreported mean $Q$ for GPT-Ada) and controlled same-model S20 ablation isolating GroundedRUA's +45.0\,pp gain from the backbone.}
  \label{fig:teaser}
\end{figure*}

Foundation models now solve long-horizon coding tasks across hundreds of turns despite frequent mistakes. Compilers, tests, and version control help agents locate errors and revise code while keeping prior work intact. In physical environments, however, a robot controller reports whether a motion reached its target, not whether the physical world changed as intended or whether earlier outcomes stayed intact. A motion can reach its target pose without moving the object, or stop short while still achieving the intended effect. Over hundreds to thousands of physically coupled interactions, this gap makes accumulating and preserving task progress far harder than choosing the next motion.

Recent robot-use agents (RUAs) bring foundation models into closed-loop physical control~\citep{qu2026roboharness,gao2026hexashell,yuan2026democratizing,lee2026robotuse,cario2026,song2026mobilerua}, while execution monitoring and recovery methods study failure reflection, verification, and localized repair~\citep{huang2022inner,liu2023reflect,zhao2026commitflow,liu2026checkvla,zeng2026reenvision}, as reviewed in Section~\ref{sec:related}. Despite rapid progress, existing systems either rely on persistent world modeling, predefined task stages, or learned recovery modules, or leave open how a generalist agent should diagnose stalled motions and repair partial outcomes without disturbing prior work. This raises a central question: when a frozen RUA chooses its own subgoals, action sequences, and recovery strategies over long horizons, how should the physical interface support verifying, preserving, and restoring physical progress?

Answering this question starts by recognizing where long-horizon reliability actually breaks. Across hundreds of interactions, individual motions rarely execute cleanly every time, so reliability breaks along the chain from physical intention to motion execution, realized physical effects, and lasting progress at three points: an intended motion may be infeasible under the current posture, an executed motion may diverge from its physical effect or stall for distinct physical reasons, or a later adjustment may undo an earlier outcome. On mobile dual-arm robots, spatial coupling links the base, torso, and both arms while temporal coupling chains grasps and placements across hundreds of steps, allowing small local deviations to cascade into task failure. Rather than perfecting every motion, reliable long-horizon robot use therefore requires grounding the closed loop in physical execution and treating \textbf{the missing physical effect as the unit of recovery}~(Fig.~\ref{fig:teaser}). As illustrated in Figure~\ref{fig:teaser}a--c, replacing status-only loops with local kinematic grounding and controller safeguards turns frequent execution deviations into localized repairs that preserve prior progress and yield large same-model gains on BEHAVIOR-1K.

To bridge these three breaks, we introduce \textbf{GroundedRUA}, a local physical execution framework that equips a frozen foundation model with lightweight, deterministic physical computation and execution-level safeguards derived solely from onboard observations and local robot state. Operating without policy training, privileged state, persistent world modeling, or scripted recovery pipelines, GroundedRUA provides the physical analogues of static checks, diagnostic tests, and versioned preservation through three composable capabilities. First, on-demand \emph{feasibility grounding} computes local 3D geometry and verifies coupled body reachability before acting. Second, automatic \emph{deviation diagnosis} reuses the same calibrated kinematic model from the pre-motion state to attribute stalled motions and tracks gripper transitions to flag uncertain grasps. Third, automatic \emph{progress continuity} enforces base stability stops, conditional release retreat, and hold-state controls for active grasps and inactive arms so local retries repair missing effects without undoing earlier work.

We evaluate GroundedRUA zero-shot across all 100 household tasks in BEHAVIOR-1K~\citep{li2023behavior} and on physical wheeled dual-arm robots, without demonstrations or cross-episode self-evolution. Driven by a single frozen GPT-6.2-Sol model across 300 BEHAVIOR-1K episodes spanning three public instances, GroundedRUA reaches a 70.7\% completion rate and a 0.809 mean progress score, rising to 78.0\% Pass@2 and 0.872 mean progress across 91 solved tasks with a second independent rollout, while raising same-effort 100-task completion over MobileRUA from 42.0\% to 63.0\%. Analyzing these 300 trajectories reveals why high completion coexists with imperfect control: 53.8\% of solved runs incur at least ten incomplete arm motions, but recovery tracks realized object outcomes rather than arrival status, retrying 42.2\% of reached lifts that fail to raise the object versus 1.5\% of lifts that succeed. To separate the physical interface from the underlying foundation model, controlled ablations and 1,780 fixed-context probes show complementary gains at matched token cost: removing action-level grounding multiplies stalled arm motions by 3.4$\times$, removing progress continuity drops 20-task completion from 75.0\% to 50.0\% as blocked drives accumulate, and stripping both drops completion by 45.0 percentage points to 30.0\% ($p = 0.004$).

Our contributions are threefold:
\begin{itemize}
  \item \textbf{A local physical execution framework for frozen foundation models.} Guided by the principle of treating the missing physical effect as the unit of recovery, we introduce GroundedRUA, a map-free, training-free framework grounded solely in onboard observations and local robot state. It integrates three composable capabilities: on-demand \emph{feasibility grounding} via local 3D geometry and forward coupled kinematics, automatic \emph{deviation diagnosis} via retrospective kinematics and gripper transition cues, and automatic \emph{progress continuity} via execution-level stability, release, and hold-state safeguards.
  \item \textbf{Empirical execution analysis and causal ablations.} Across 300 BEHAVIOR-1K trajectories and 1,780 fixed-context probes, we quantify bidirectional mismatches between controller arrival status and realized object effects and show that recovery tracks physical outcomes rather than binary arrival flags. Controlled ablations at matched inference cost further isolate complementary causal gains, with action-level grounding cutting stalled arm motions and progress continuity preventing cascading breakdowns (75.0\% versus 30.0\% completion).
  \item \textbf{Zero-shot benchmark and physical robot validation.} Evaluated zero-shot without demonstrations, persistent maps, or cross-episode self-evolution across all 100 BEHAVIOR-1K tasks, GroundedRUA reaches 70.7\% single-attempt completion (78.0\% Pass@2 across 91 solved tasks), outperforms prior generalist RUAs by 21.0 percentage points at matched reasoning effort, and transfers directly to physical wheeled dual-arm robots.
\end{itemize}

\section{Method}
\label{sec:method}

\begin{figure*}[t]
  \centering
  \includegraphics[width=\textwidth]{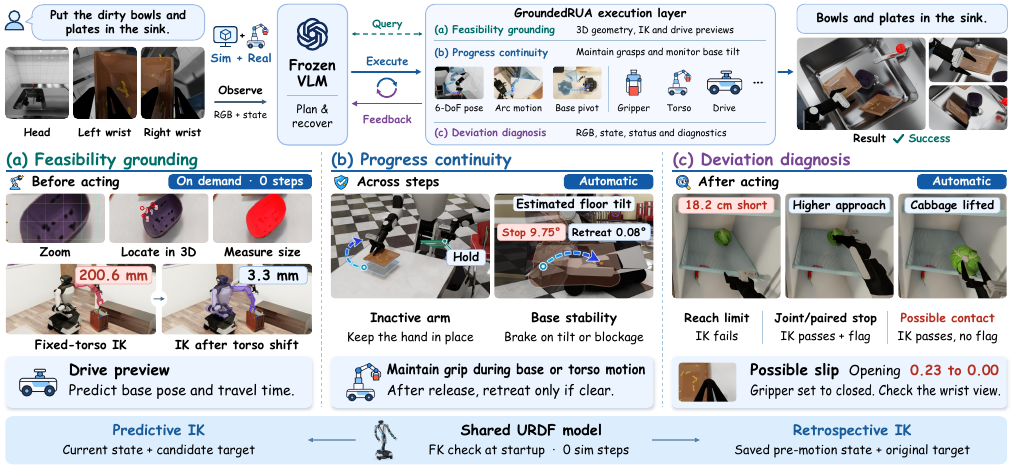}
  \caption{\textbf{The GroundedRUA execution loop.} The top row shows how the robot completes BEHAVIOR-1K task T85 by placing the dirty bowls and plates in the sink. (a)~\textbf{Query.} Before acting, the frozen VLM can query 3D geometry and preview arm or base motion without advancing the simulation (dashed arrow). (b)~\textbf{Execute.} The controller maintains grasps and monitors base stability across steps. (c)~\textbf{Feedback.} The controller reports stalls and possible slips with the updated observations. A shared URDF model supports both reachability prediction and stall diagnosis. In the fridge example, the hand stops 18.2\,cm short of a reachable target. The controller flags possible contact, and the VLM chooses a higher approach.}
  \label{fig:method}
\end{figure*}

Figure~\ref{fig:method} shows how GroundedRUA separates physical checks from recovery decisions. The frozen VLM chooses actions and plans recovery. The execution layer checks feasibility on demand, preserves progress during motion, and reports deviations afterward.

\subsection{Problem Formulation and Architectural Separation}
\label{sec:method-problem}

We consider long-horizon mobile dual-arm manipulation spanning hundreds to thousands of coupled physical steps. Prior to action $a_t$ at decision turn $t$, the agent observes onboard head and dual-wrist RGB views $o_{t-1}$ and local proprioceptive state
\begin{equation*}
  x_{t-1} = \bigl(q_{t-1}^{\text{tr}},\, q_{t-1}^L,\, q_{t-1}^R,\, g_{t-1}^L,\, g_{t-1}^R,\, c_{t-1}^L,\, c_{t-1}^R,\, v_{t-1}^{\text{base}}\bigr),
\end{equation*}
comprising torso joints $q_{t-1}^{\text{tr}}$, arm joints $q_{t-1}^{L,R}$, normalized measured gripper openings $g_{t-1}^{L,R}$, commanded normalized gripper openings $c_{t-1}^{L,R}$ (where $0$ is fully closed), and local base velocity $v_{t-1}^{\text{base}}$, and receives the updated observation $(o_t, x_t)$ after executing $a_t$. All observations and commands operate exclusively in the instantaneous \texttt{robot\_base} frame, without global localization, persistent 3D mapping, or privileged object states. Given a natural-language instruction and public task conditions, a frozen foundation model $\pi$ emits bounded local commands $a_t$ over arm pose motions, gripper control, local base displacements, and torso adjustments~(Table~\ref{tab:tool-summary}).

To analyze where ungrounded closed loops break down over long horizons, we decompose each physical interaction into four stages:
\begin{equation}
  z_t \;\longrightarrow\; (a_t, s_t^{\text{ctrl}}) \;\longrightarrow\; e_t \;\longrightarrow\; \mathcal{P}_t,
  \label{eq:chain}
\end{equation}
where $z_t$ denotes the agent's physical intention, $a_t$ is the executed command returning controller status $s_t^{\text{ctrl}}$ (arrival flag, pose residual, and stop reason), $e_t$ is the realized physical effect on objects or fixtures, and $\mathcal{P}_t$ represents accumulated task progress.

On a wheeled dual-arm humanoid, spatial and temporal coupling introduce three structural failure modes along Eq.~\eqref{eq:chain}:
\begin{itemize}
  \item \emph{Pre-action feasibility gap ($z_t \to a_t$):} because the mobile base, articulated torso, and both arms share one kinematic chain (\emph{spatial coupling}), 2D onboard views do not expose whether a target pose is reachable under the current posture or which torso adjustment restores reachability.
  \item \emph{Post-action status ambiguity ($(a_t, s_t^{\text{ctrl}}) \to e_t$):} identical \texttt{incomplete} receipts conflate workspace reach limits, joint bounds, and external contact obstructions that require opposite corrective actions, whereas nominal \texttt{reached} receipts conceal silent grasp failures.
  \item \emph{Cross-step progress coupling ($e_t \to \mathcal{P}_t$):} long-horizon completion requires a conjunction of goal predicates $\bigwedge_{m=1}^{M} p_m$ to hold simultaneously (\emph{temporal coupling}). Under rigid-body coupling, a local repair for one missing effect can release a held object, displace a placed item, or tip the chassis.
\end{itemize}

\paragraph{Division of labor and trigger design.}
The frozen model $\pi$ plans actions and decides how to recover. The execution layer provides \emph{action-level physical grounding} (Section~\ref{sec:method-kinematics}) and \emph{execution-level progress continuity} (Section~\ref{sec:method-continuity}). We evaluate both in Section~\ref{sec:exp-ablations}. The model queries geometry and reachability \emph{on demand}. Diagnosis and safeguards run \emph{automatically} because RGB images and arrival flags alone cannot reliably reveal stall causes, hidden slips, or coupled disturbances.

\subsection{Bidirectional Local Kinematics and Execution Diagnosis}
\label{sec:method-kinematics}

GroundedRUA uses the same local URDF chain to predict reachability before motion and diagnose stalls afterward. At startup, it builds the chain from \texttt{robot\_base} to each grasp site and enables these checks only if forward kinematics matches measured hand poses within the tolerances in Table~\ref{tab:config-mapping}.

\paragraph{Forward feasibility grounding.}
On demand, the model projects targets from onboard RGB-D views into metric 3D coordinates in \texttt{robot\_base} without a persistent map (Fig.~\ref{fig:method}a). For any candidate end-effector pose $T^* \in \mathrm{SE}(3)$ on arm $k \in \{L, R\}$ and torso posture $q^{\text{tr}}$, a zero-step \texttt{dry\_run} query evaluates bounded damped least-squares inverse kinematics first with the torso fixed at $q^{\text{tr}}$ (set to the current posture $q_{t-1}^{\text{tr}}$ before acting) and, if infeasible, jointly over torso and arm joints:
\begin{equation}
  \begin{aligned}
    \mathrm{IK}_{\text{arm}}(T^*, q^{\text{tr}})
    &= \arg\min_{q^{k} \in \mathcal{Q}^{k}} d\bigl(\mathrm{FK}(q^{\text{tr}}, q^{k}), T^*\bigr), \\
    \mathrm{IK}_{\text{coupled}}(T^*)
    &= \arg\min_{(q^{\text{tr}}, q^{k}) \in \mathcal{Q}} d\bigl(\mathrm{FK}(q^{\text{tr}}, q^{k}), T^*\bigr),
  \end{aligned}
  \label{eq:ik}
\end{equation}
where $d(\cdot,\cdot)$ denotes weighted $\mathrm{SE}(3)$ pose residual and $\mathcal{Q}^{k}, \mathcal{Q}$ denote joint-limit bounds. The fixed-torso query returns reachability, pose residual, joints near limits, and estimated control steps. Whenever $T^*$ is unreachable under $q_{t-1}^{\text{tr}}$, the coupled query re-verifies arm reachability at the solved torso posture and returns candidate torso targets or indicates that base relocation is required. Base displacements similarly support zero-step path previews. Because these previews model only the robot kinematic chain and not scene obstacles, they serve as fast geometric options that the model weighs against visual clearance and bimanual constraints.

\paragraph{Retrospective stall attribution.}
Posture changes can invalidate a preview, and obstacles can block a reachable pose. When the arm stops short of $T^*$ with an \texttt{incomplete} receipt, GroundedRUA diagnoses the stall (Fig.~\ref{fig:method}c) by re-evaluating Eq.~\eqref{eq:ik} from the \emph{saved pre-motion state $x_{t^-}$} without advancing simulation. Comparing free-space reachability at $q_{t^-}^{\text{tr}}$ with the receipt $s_t^{\text{ctrl}}$ distinguishes three causes without a collision map or torque sensing.
\begin{itemize}
  \item \emph{Workspace reach limit} ($\mathrm{IK}_{\text{arm}}(T^*, q_{t^-}^{\text{tr}})$ infeasible): the motion exceeded local reach; GroundedRUA additionally queries $\mathrm{IK}_{\text{coupled}}(T^*)$ to propose viable torso targets or advise base relocation and orientation adjustment.
  \item \emph{Joint-bound or coupled stop} ($\mathrm{IK}_{\text{arm}}$ feasible, bound triggered): execution was interrupted by a straight-path joint limit or a sibling-arm halt, guiding the model toward an intermediate waypoint or single-arm execution.
  \item \emph{Contact obstruction} ($\mathrm{IK}_{\text{arm}}$ feasible, no bound triggered): because the target was kinematically reachable from $x_{t^-}$ without hitting joint bounds, stopping short indicates likely environmental contact or path obstruction rather than workspace unreachability, guiding retraction or rerouting rather than futile torso adjustments.
\end{itemize}

\paragraph{Cross-step grasp-loss monitoring.}
While retrospective kinematics resolves ambiguity in \texttt{incomplete} receipts, the converse failure occurs when a move returns a nominal \texttt{reached} receipt after an object has silently slipped from the hand. After any non-grasp, non-release action $a_t$, GroundedRUA checks each arm's commanded opening $c_t^k$ and measured normalized gripper opening $g_t^k$ against the previous receipt:
\begin{equation}
  \mathbb{I}_{\text{slip}}^k(t) =
  \mathbb{I}\bigl[c_{t-1}^k, c_t^k \le \tau_c \wedge g_{t-1}^k > \tau_h \wedge g_t^k \le \tau_e\bigr],
  \label{eq:slip}
\end{equation}
with fixed thresholds $(\tau_c, \tau_h, \tau_e)$ shared across all tasks~(Table~\ref{tab:config-mapping}). When $\mathbb{I}_{\text{slip}}^k(t) = 1$, the gripper stayed commanded closed while its fingers collapsed from held-open to empty. GroundedRUA surfaces this transition strictly as a verification cue prompting targeted wrist-camera inspection, leaving recovery decisions to the model.

\subsection{Progress-Preserving Execution Safeguards}
\label{sec:method-continuity}

Because long-horizon completion requires accumulated subgoals $\mathcal{P}_t$ to remain satisfied concurrently, local recovery succeeds only when repairing a missing effect does not regress prior physical commitments. In an ungrounded interface, single-step repairs induce coupled disturbances: moving one arm drifts the other, driving the base releases a held item or tips the chassis on an obstacle, and opening a gripper drags a freshly placed object during manual withdrawal.

To preserve progress across steps (Fig.~\ref{fig:method}b), the controller suppresses these coupled disturbances by enforcing three deterministic controller setpoints and safety bounds during single-arm moves, non-grasp locomotion or torso adjustments, and base drives, respectively:
\begin{equation}
  T_t^{\text{ref},\bar{k}} = T_{t^-}^{\bar{k}}, \qquad
  c_t^{\text{ref},k} = c_{t^-}^k, \qquad
  \theta_t^{\text{floor}} \le \theta_{\max},
  \label{eq:continuity}
\end{equation}
paired with early blockage braking and conditional release retreat:
\begin{itemize}
  \item \emph{Inactive-arm task-space hold ($T_t^{\text{ref},\bar{k}} = T_{t^-}^{\bar{k}}$):} during any single-arm move of arm $k$, the controller sets the inactive arm $\bar{k}$'s target to its pre-motion end-effector pose $T_{t^-}^{\bar{k}}$ in \texttt{robot\_base}, stabilizing held items or articulated fixtures during active-arm recovery.
  \item \emph{Persistent grasp and torso intent ($c_t^{\text{ref},k} = c_{t^-}^k$):} during base drives and torso adjustments, the controller tracks measured arm joints while carrying forward each arm's commanded gripper opening $c_{t^-}^k$ and accepted torso targets so locomotion and posture shifts preserve grasped objects.
  \item \emph{Base stability and release clearance ($\theta_t^{\text{floor}} \le \theta_{\max}$):} base drives brake early upon sustained blockage or whenever head-depth floor tilt $\theta_t^{\text{floor}}$ exceeds $\theta_{\max}$ before the chassis can tip, and object release pairs gripper opening with conditional straight-line retreat so withdrawing clears placed items without disturbing them.
\end{itemize}
By enforcing these task-agnostic safeguards at the control layer, GroundedRUA enables the frozen foundation model to target each recovery step narrowly to the missing physical effect while preserving accumulated task progress.

\subsection{Closed-Loop Execution and Cross-Embodiment Portability}
\label{sec:method-cycle}

At each turn $t$ (Algorithm~\ref{alg:groundedrua}), $\pi$ reviews observations and feedback, optionally queries RGB-D geometry or previews motion at zero step cost, then issues one command $a_t$. The controller saves $x_{t^-}$, executes $a_t$ under Eq.~\eqref{eq:continuity}, and returns updated RGB views, state $x_t$, and any stall diagnosis or grasp-loss cue. The loop requires neither an oracle tracker nor scripted recovery.

\begin{algorithm}[t]
  \caption{GroundedRUA Closed-Loop Execution}
  \label{alg:groundedrua}
  \begin{algorithmic}[1]
    \STATE {\bfseries Input:} Frozen model $\pi$, calibrated URDF, task instruction $\ell$
    \STATE Build local URDF kinematic chains; verify forward kinematics against measured end-effector poses
    \STATE Observe initial RGB $o_0$ and local state $x_0$; initialize context $\mathcal{H}_0 \leftarrow \{(\ell, o_0, x_0)\}$
    \FOR{decision turn $t = 1, 2, \dots, T$}
      \WHILE{$\pi(\mathcal{H}_{t-1})$ requests a zero-step local query}
        \STATE Compute local 3D geometry in \texttt{robot\_base} or reachability preview via Eq.~\eqref{eq:ik}
        \STATE Append read-only response to $\mathcal{H}_{t-1}$ without stepping the robot
      \ENDWHILE
      \STATE Emit physical command $a_t \leftarrow \pi(\mathcal{H}_{t-1})$; terminate if task completed
      \STATE Save pre-motion state $x_{t^-} \leftarrow x_{t-1}$
      \STATE Execute $a_t$ under the safeguards in Eq.~\eqref{eq:continuity} and blockage/release guards
      \STATE Observe post-action RGB $o_t$, local state $x_t$, and controller receipt $s_t^{\text{ctrl}}$; set $f_t \leftarrow \{s_t^{\text{ctrl}}\}$
      \IF{$a_t$ is an arm motion stopping short of $T^*$}
        \STATE Evaluate retrospective $\mathrm{IK}_{\text{arm}}(T^*, q_{t^-}^{\text{tr}})$ (and $\mathrm{IK}_{\text{coupled}}(T^*)$ if infeasible); append attribution to $f_t$
      \ENDIF
      \IF{grasp-loss indicator $\mathbb{I}_{\text{slip}}^k(t) = 1$ in Eq.~\eqref{eq:slip} for either arm $k \in \{L, R\}$}
        \STATE Append wrist-camera verification cue to $f_t$
      \ENDIF
      \STATE Update interaction context $\mathcal{H}_t \leftarrow \mathcal{H}_{t-1} \cup \{(a_t, o_t, x_t, f_t)\}$
    \ENDFOR
  \end{algorithmic}
\end{algorithm}

\paragraph{Map-free local computation and portability.}
Operating strictly in the instantaneous \texttt{robot\_base} frame yields two structural properties. First, task-level semantic memory, such as which room contains a target fixture or which subgoals remain, resides in the frozen model's interaction context, while all 3D projections, bidirectional IK queries, and continuity checks are recomputed deterministically on CPU in milliseconds, avoiding the drift and maintenance overhead of persistent 3D maps. Second, because every physical operator depends solely on calibrated camera parameters, standard joint states, and the robot URDF, deploying GroundedRUA on a physical wheeled dual-arm robot requires binding only its URDF, camera calibration, and local motion primitives, leaving the grounding and recovery loop unchanged. Full tool interfaces and fixed thresholds are provided in Appendix~\ref{app:schemas}.

\section{Experiments}
\label{sec:experiments}

We evaluate GroundedRUA across multi-room household manipulation tasks to answer four questions: (1)~how well does GroundedRUA perform across all 100 BEHAVIOR-1K tasks and reasoning efforts; (2)~how do action-level physical grounding and execution-level progress continuity causally and complementarily affect completion and reliability under identical model inference; (3)~why does local physical grounding work across 300 full-benchmark trajectories and 1,780 fixed-context probes; and (4)~does the same local framework transfer zero-shot to physical wheeled dual-arm robots?

\subsection{Evaluation Setup}
\label{sec:exp-setup}

Our primary evaluation uses BEHAVIOR-1K~\citep{li2023behavior} on a wheeled dual-arm humanoid robot, Galaxea R1 Pro, equipped with a holonomic mobile base, four-joint articulated torso, dual seven-degree-of-freedom arms with parallel grippers, and onboard head and dual-wrist RGB-D cameras. Every observation and command operates strictly in the local \texttt{robot\_base} frame without global pose truth, persistent 3D maps, privileged object coordinates, or online evaluator progress feedback. We evaluate all 100 tasks zero-shot with seed~0 and native step budgets. For each task, GroundedRUA Medium uses public instance~301 and GroundedRUA Max uses public instances~301, 306, and 308. We report full-task success rate (SR), which requires all goal predicates to hold simultaneously at termination, and mean official progress $Q \in [0, 1]$. For controlled ablations, we evaluate on a fixed 20-task subset denoted S20 on instance~301 with seed~0, taking the first 20 tasks from a fixed randomly shuffled 50-task mechanism-coverage pool~(Appendix~\ref{app:stats-audits}) under identical GPT-6.2-Sol Max.

\subsection{Overall 100-Task Performance on BEHAVIOR-1K}
\label{sec:exp-main}

\begin{table*}[t]
  \caption{\textbf{Full-benchmark BEHAVIOR-1K 2026 performance across all 100 tasks.}
  We report full-task success rate (SR) and mean goal progress ($Q$); best single-attempt and Pass@2 values per column are \textbf{bolded}. Prior systems are listed on their reported splits for context and are not directly paired; zero-shot robot-use agents are evaluated on instance~301, with GroundedRUA Max averaged across instances~301, 306, and 308 (300 episodes).}
  \label{tab:main-results}
  \vskip 0.05in
  {\tablestyle{6.0pt}{1.16}
  \begin{tabularx}{\textwidth}{@{}>{\hsize=1.22\hsize}X >{\hsize=0.78\hsize}X x{62} x{58}@{}}
    \toprule
    System & Approach / Backbone & SR (\%) $\uparrow$ & Mean $Q$ $\uparrow$ \\
    \midrule
    \multicolumn{4}{@{}l}{\textit{\textcolor{subgray}{Prior policies, self-evolving systems, and frontier models}}} \\
    RLC~\citep{larchenko2026one} & Trained VLA + coding agent & 27.3 & 0.446 \\
    Mixture of Policies~\citep{han2026mixture} & Routed VLAs + self-improvement & 30.4 & 0.481 \\
    A$^2$-WLA~\citep{liang2026agentic} & Task-routed VLAs & 40.6 & 0.604 \\
    IF1001~\citep{he2026wam} & World-action model & 41.2 & 0.615 \\
    A$^2$-MEAS~\citep{liang2026agentic} & VLA + agentic correction & 45.4 & 0.641 \\
    HiPhys-RSI~\citep{huawei2026hiphys} & Physical self-improvement & 48.2 & 0.683 \\
    GPT-6.3 Astra~\citep{openai2026voyager} & Frontier model & 40.4 & --- \\
    GPT-Ada~\citep{openai2026voyager} & Frontier model & 60.8 & --- \\
    \midrule
    \multicolumn{4}{@{}l}{\textit{\textcolor{subgray}{Zero-shot generalist robot-use agents (no training, demonstrations, or self-evolution)}}} \\
    RoboHarness V2~\citep{qu2026roboharness} & GPT-6 Astra Medium & 26.0 & 0.457 \\
    MobileRUA~\citep{song2026mobilerua} & GPT-6.2-Sol Medium & 42.0 & 0.549 \\
    \rowcolor{oursbg}
    \textbf{GroundedRUA (Ours)} & GPT-6.2-Sol Medium & 63.0 & 0.731 \\
    \rowcolor{oursbg}
    \textbf{GroundedRUA (Ours)} & GPT-6.2-Sol Max & \textbf{70.7} & \textbf{0.809} \\
    \rowcolor{oursbg}
    \textbf{GroundedRUA (Ours, Pass@2)} & GPT-6.2-Sol Max & \textbf{78.0} & \textbf{0.872} \\
    \bottomrule
  \end{tabularx}\par}
  \vskip 2pt
  {\footnotesize\noindent Dashes denote unreported scores. Pass@2 allows one independent retry on failed episodes.\par}
  \vskip 0.04in
\end{table*}

In Table~\ref{tab:main-results}, RoboHarness V2, MobileRUA~\citep{song2026mobilerua}, and GroundedRUA Medium all use public instance~301. MobileRUA provides the closest comparison because it also uses GPT-6.2-Sol Medium. GroundedRUA completes 63 of 100 tasks versus 42 for MobileRUA, a gain of 21.0 percentage points in SR and 0.182 in mean $Q$, without online TSDF mapping or demonstration priors.

With GPT-6.2-Sol Max across public instances 301, 306, and 308, GroundedRUA completes 212 of 300 episodes (70.7\% SR, mean $Q = 0.809$), with per-instance SRs of 72.0\%, 69.0\%, and 71.0\%, respectively. GroundedRUA Max solves 86 of the 100 tasks on at least one instance, succeeding on all three instances for 55 tasks, on two for 16, on one for 15, and on none for 14. Allowing one independent retry on failed episodes (Pass@2) raises completion to 234 of 300 episodes (78.0\% SR, mean $Q = 0.872$), reaching 77.0\%, 76.0\%, and 81.0\% across instances 301, 306, and 308 and solving 91 of the 100 unique tasks. OpenAI reports 60.8\% SR for GPT-Ada~\citep{openai2026voyager} without specifying the evaluation instances. Section~\ref{sec:exp-ablations} isolates individual mechanisms under an identical backbone and execution stack.

\begin{figure}[t]
  \centering
  \includegraphics[width=\columnwidth]{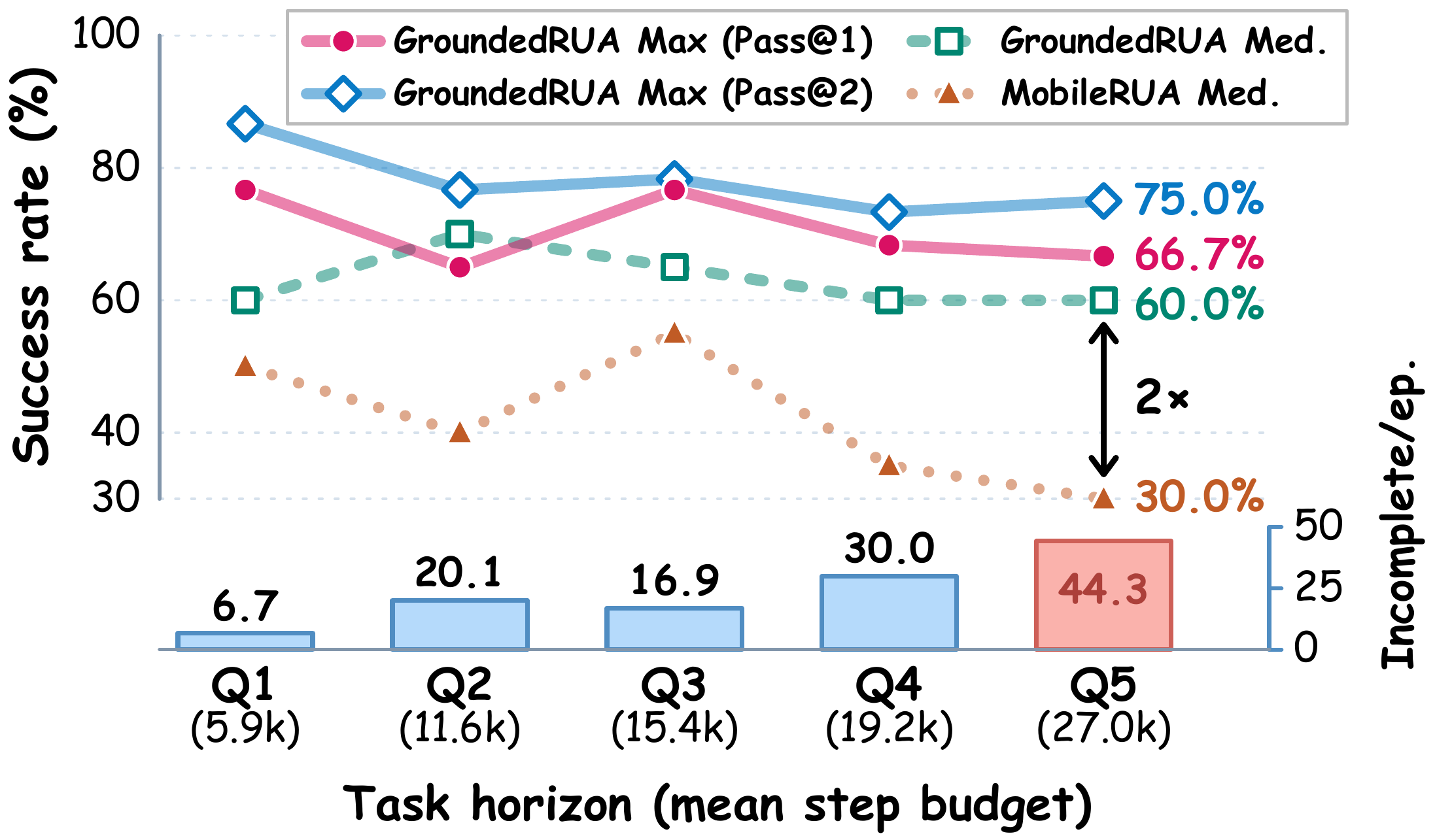}
  \caption{\textbf{Completion across task horizons.} Each quintile contains 20 tasks ranked by step budget. Curves show task completion rate (left axis): Max results cover three instances (60 episodes per quintile) for both Pass@1 and Pass@2 rollouts, while Medium results compare GroundedRUA against MobileRUA on instance~301, where GroundedRUA solves 12 of the 20 longest tasks versus 6 for MobileRUA. Bars show the mean number of incomplete single-arm motions per Pass@1 episode with Max (right axis).}
  \label{fig:horizon-scaling}
\end{figure}

\paragraph{Long-horizon reliability holds as incomplete motions accumulate.}
To test whether GroundedRUA's gains concentrate on short tasks or persist over extended horizons, Figure~\ref{fig:horizon-scaling} partitions all 100 BEHAVIOR-1K tasks into five equal 20-task quintiles by official step budget, from Q1 (mean 5.9k steps) to Q5 (mean 27.0k steps, 4.6$\times$ longer). On GroundedRUA Max, incomplete single-arm moves rise 6.6$\times$ from 6.7 per episode in Q1 to 44.3 in Q5, while Pass@1 strict completion remains stable between 65.0\% and 76.7\% (66.7\% in Q5, Spearman $\rho = -0.044$), mean $Q$ holds near 0.80 throughout (0.829 in Q1 to 0.803 in Q5, $\rho = +0.006$), and Pass@2 remains between 73.3\% and 86.7\% (75.0\% in Q5). At matched GPT-6.2-Sol Medium effort on instance~301, GroundedRUA Medium stays flat from 60.0\% in Q1 to 60.0\% in Q5 ($\rho = -0.030$), whereas MobileRUA drops from 50.0\% in Q1 to 30.0\% in Q5. On the 20 longest tasks in Q5, GroundedRUA Medium doubles MobileRUA's completion rate (60.0\% versus 30.0\%) and leads by 0.142 in mean $Q$ (0.654 versus 0.512), showing that local physical grounding prevents motion imperfections from compounding into long-horizon collapse.

\subsection{Controlled Ablations: Isolating GroundedRUA from the Backbone}
\label{sec:exp-ablations}

\begin{figure*}[t]
  \centering
  \includegraphics[width=\textwidth]{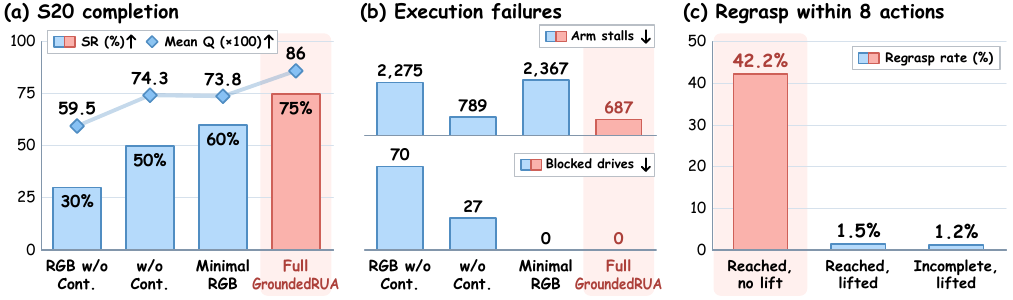}
  \caption{\textbf{Complementary ablation gains on S20 and effect-aligned recovery across 300 episodes.} (a)~Under identical GPT-6.2-Sol Max inference on S20, removing action-level grounding and progress continuity drops completion from 75.0\% to 30.0\% and mean $Q$ from 0.860 to 0.595 at matched token cost (exact paired $p$-values in Appendix~\ref{app:stats-audits}). (b)~The two axes suppress distinct physical failures: action-level grounding cuts stalled arm reaches from 2,367 to 687, while progress continuity eliminates sustained blocked drives and severe chassis tilts. (c)~Across 300 full-benchmark episodes, observed 8-action regrasp rates follow realized lift outcomes rather than controller arrival status, retrying 42.2\% of missed reached lifts versus 1.5\% of successful lifts and 1.2\% of lifted stalls.}
  \label{fig:analysis-ablation}
\end{figure*}

\begin{table*}[t]
  \caption{\textbf{Controlled ablation on S20 under identical GPT-6.2-Sol Max inference.} Across 20 paired BEHAVIOR-1K tasks (instance~301, seed~0), removing action-level physical grounding multiplies stalled arm motions, whereas removing execution-level progress continuity induces blocked drives; stripping both drops completion from 75.0\% to 30.0\%.}
  \label{tab:ablation-main}
  \vskip 0.05in
  {\tablestyle{3.0pt}{1.22}
  \begin{tabularx}{\textwidth}{@{}Xccccccccc@{}}
    \toprule
    Configuration & 3D & Fbk. & Cont. & SR (\%) $\uparrow$ & Mean $Q$ $\uparrow$ & Stalled Arms $\downarrow$ & Stalled Steps $\downarrow$ & Repeat $\downarrow$ & Blocked $\downarrow$ \\
    \midrule
    Minimal RGB w/o Continuity & \xmark & \xmark & \xmark & 30.0 \textcolor{subgray}{\scriptsize(6/20)} & 0.595 & 2,275 & 103,271 & 28 & \textcolor{warnred}{70} \\
    Minimal RGB (w/ Continuity) & \xmark & \xmark & \cmark & 60.0 \textcolor{subgray}{\scriptsize(12/20)} & 0.738 & 2,367 & 101,935 & 47 & \textbf{0} \\
    Minimal Local 3D (w/ Continuity) & \cmark & \xmark & \cmark & 55.0 \textcolor{subgray}{\scriptsize(11/20)} & 0.719 & 1,692 & 73,869 & 15 & \textbf{0} \\
    w/o Progress Continuity & \cmark & \cmark & \xmark & 50.0 \textcolor{subgray}{\scriptsize(10/20)} & 0.743 & 789 & 36,156 & \textbf{4} & \textcolor{warnred}{27} \\
    w/o Pre- \& Post-Action Feedback & \cmark & \xmark & \cmark & 70.0 \textcolor{subgray}{\scriptsize(14/20)} & 0.834 & 919 & 43,505 & 7 & \textbf{0} \\
    \midrule
    \rowcolor{oursbg}
    \textbf{Full GroundedRUA} & \cmark & \cmark & \cmark & \textbf{75.0} \textcolor{subgray}{\scriptsize(15/20)} & \textbf{0.860} & \textbf{687} & \textbf{30,692} & 5 & \textbf{0} \\
    \bottomrule
  \end{tabularx}\par}
  \vskip 2pt
  {\footnotesize\noindent Modules: \textbf{3D} = local 3D geometry, \textbf{Fbk.} = feasibility and diagnostic feedback, \textbf{Cont.} = progress continuity. Best values per column are \textbf{bolded}; statistical tests and execution parameters are in Appendix~\ref{app:details}.\par}
  \vskip 0.04in
\end{table*}

To separate our physical execution framework from the underlying foundation model, Table~\ref{tab:ablation-main} and Figure~\ref{fig:analysis-ablation}a--b compare paired S20 ablations on identical GPT-6.2-Sol Max.

\begin{figure*}[t]
  \centering
  \includegraphics[width=\textwidth]{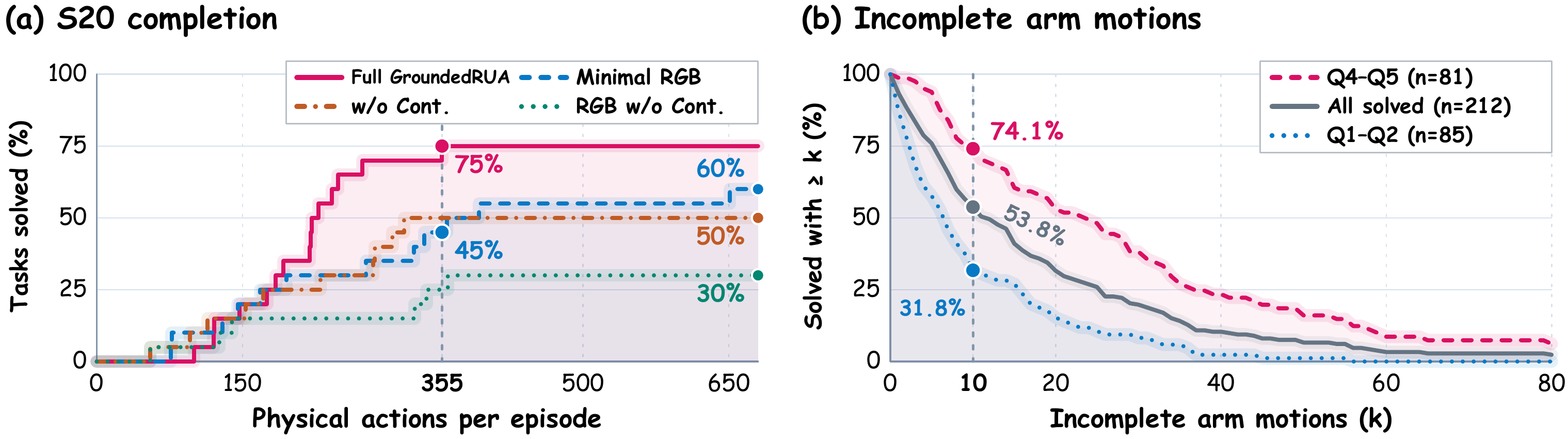}
  \caption{\textbf{Action-budget efficiency and tolerance to incomplete motions.} (a)~Action-level grounding accelerates convergence: within 355 physical actions per episode, Full GroundedRUA solves all 15/20 S20 tasks (75\%) versus 9/20 (45\%) for Minimal RGB with continuity, which needs 651 actions to reach 60\%. (b)~Reliable completion coexists with frequent local deviations: among the 212 solved GroundedRUA Max episodes, 114 (53.8\%) sustain at least ten incomplete single-arm motions, rising from 31.8\% (27/85) in Q1--Q2 to 74.1\% (60/81) in Q4--Q5.}
  \label{fig:efficiency-tolerance}
\end{figure*}

\paragraph{Full grounding and continuity drive a 45.0 pp gain at matched inference cost.}
Stripping both action-level grounding and execution-level progress continuity down to an ungrounded RGB-and-status baseline, \texttt{Minimal RGB w/o Continuity}, drops strict 20-task completion from 75.0\% to 30.0\%, winning 9 Full-only tasks to 0 ($p = 0.004$), and lowers mean $Q$ from 0.860 to 0.595. Across execution metrics, removing GroundedRUA's grounding triples stalled single-arm reaches and wasted stalled steps, inflates physical actions by 39.9\% and total simulation steps by 28.4\%, and drives sustained blocked base drives from 0 to 70 alongside 5 severe chassis tilts of at least $45^\circ$. Notably, Full GroundedRUA achieves this 45.0 percentage point gain at virtually identical inference volume, using 10,145 versus 10,253 model requests and 2.14B versus 2.18B tokens. Looking beyond final completion, Figure~\ref{fig:efficiency-tolerance}a shows how strongly action-level grounding accelerates execution: Full GroundedRUA reaches its full 75.0\% completion within 355 physical actions per episode, whereas \texttt{Minimal RGB (w/ Continuity)} completes only 45.0\% at that budget (a 30.0 percentage point gap) and requires up to 651 actions of repeated trial-and-error to reach 60.0\%.

\paragraph{Action-level grounding and progress continuity solve complementary failure modes.}
Comparing intermediate ablations isolates a clean dissociation between the two halves of GroundedRUA~(Fig.~\ref{fig:analysis-ablation}b). Retaining the four remaining continuity controls, namely base stall stop, tilt stop, task-space inactive-arm hold, and persistent grasp intent, on top of the minimal RGB baseline yields \texttt{Minimal RGB (w/ Continuity)}, which already omits release retreat. Relative to \texttt{Minimal RGB w/o Continuity}, these continuity safeguards lift completion by 30.0 percentage points to 60.0\% at 6 wins to 0, raise mean $Q$ by 0.144, and eliminate sustained blocked drives from 70 to 0 and severe tilts from 5 to 0, while leaving stalled arm reaches untouched at 2,367 versus 2,275.

Conversely, retaining full 3D perception, feasibility grounding, and deviation diagnosis while removing all five continuity safeguards yields \texttt{w/o Progress Continuity}. Relative to \texttt{Minimal RGB w/o Continuity}, action-level grounding cuts stalled arm reaches by 65.3\% from 2,275 to 789, cuts repeated stalls from 28 to 4, reduces physical actions by 30.4\%, and raises mean $Q$ by 0.148. Relative to Full GroundedRUA, however, disabling progress continuity still drops completion by 25.0 percentage points to 50.0\% at 6 wins to 1 and lowers mean $Q$ to 0.743 as sustained blocked drives jump from 0 to 27 and severe tilts rise from 0 to 3. Trajectory inspection of the six Full-only wins confirms coupled progress breakdowns: T65 tips to $92.6^\circ$ while carrying a bag through a doorway~(Fig.~\ref{fig:recovery-trajectories}c), T67 drops a placed container during manual post-release retreat, T07 suffers a $70^\circ$ tilt and four blocked drives before missing a final placement, and T08, T10, and T43 end in budget exhaustion or incomplete closure.

\paragraph{Isolating pre- and post-action feedback and local 3D perception.}
Removing only pre- and post-action feedback while keeping 3D geometry, execution options, and continuity in \texttt{w/o Pre- \& Post-Action Feedback} lowers S20 SR modestly to 70.0\% at 14 of 20, with 32 of 49 versus 29 of 49 on the broader stratified 50-task set, while significantly increasing stalled arm reaches by 33.8\% and wasted stalled steps by 41.7\%. Conversely, adding local 3D perception without feedback or motion options in \texttt{Minimal Local 3D (w/ Continuity)} reaches 55.0\% SR while cutting repeated stalls from 47 to 15 relative to \texttt{Minimal RGB (w/ Continuity)}.

\subsection{Execution Mechanism Analysis: Why Local Grounding Works}
\label{sec:exp-anatomy}

To explain why local physical grounding yields such large gains across 100 everyday tasks, we audit all 300 episodes spanning 61,790 physical actions and 3.07M simulation steps, paired with 1,780 fixed-context decision probes.

\paragraph{Frequent motion imperfections coexist with task completion.}
Restricting to single-arm, non-contact, non-terminal pose moves, 198 of 212 solved episodes (93.4\%) contain at least one incomplete motion, with a median of 11 and a maximum of 139. Figure~\ref{fig:efficiency-tolerance}b shows the share of solved episodes sustaining at least $k$ incomplete motions: 75.9\% at $k=5$, 53.8\% at $k=10$, and 6.6\% at $k=50$. At $k=10$, this share is more than twice as high on long-horizon tasks (Q4--Q5, 74.1\%) as on short tasks (Q1--Q2, 31.8\%), showing that reliable completion emerges from absorbing and selectively recovering from local execution deviations rather than achieving error-free individual moves.

\begin{table}[t]
  \caption{\textbf{Bidirectional mismatch between controller arrival status and realized physical object effects.} Statistics cover matched single-arm manipulation moves audited against independent simulator object trajectories across 300 BEHAVIOR-1K episodes. Lift requires $\ge 4$\,cm object rise, transport requires hand-object co-motion, and release requires stable separation (robustness checks in Appendix~\ref{app:stats-audits}).}
  \label{tab:motion-effect}
  \vskip 0.05in
  \begin{center}
    {\tablestyle{2.5pt}{1.20}
    \begin{tabular*}{\columnwidth}{@{\extracolsep{\fill}}lcc@{}}
      \toprule
      Operation & Reached $\to$ No Eff. & Incomplete $\to$ Held \\
      \midrule
      Single-arm lift & \textbf{10.9\%} \textcolor{subgray}{\scriptsize(231/2,128)} & \textbf{60.7\%} \textcolor{subgray}{\scriptsize(359/591)} \\
      Bimanual lift & \textbf{21.1\%} \textcolor{subgray}{\scriptsize(16/76)} & \textbf{65.9\%} \textcolor{subgray}{\scriptsize(27/41)} \\
      Loaded transport & \textbf{4.8\%} \textcolor{subgray}{\scriptsize(80/1,653)} & \textbf{28.4\%} \textcolor{subgray}{\scriptsize(25/88)} \\
      Release separation & \textbf{29.6\%} \textcolor{subgray}{\scriptsize(179/605)} & \textbf{61.7\%} \textcolor{subgray}{\scriptsize(127/206)} \\
      \bottomrule
    \end{tabular*}}
  \end{center}
  \vskip -0.1in
\end{table}

\paragraph{Controller status diverges bidirectionally from physical effects.}
Aligning controller receipts with independent simulator object trajectories reveals systematic mismatch in both directions~(Table~\ref{tab:motion-effect}). Across matched single-arm lifts, 10.9\% of reached moves fail to raise the object by 4\,cm, whereas 60.7\% of incomplete moves still achieve the lift. Gripper-frame validation over logged pose trajectories confirms that during subsequent carry moves, 99.8\% of incomplete actions (1,124 of 1,126) keep the held item intact, and raw normalized gripper opening alone agrees with hand-frame physical truth in 98.9\% of post-grasp lifts. Robustness checks for 30-step persistence and lift-threshold sensitivity are summarized in Appendix~\ref{app:stats-audits}.

\begin{figure*}[t]
  \centering
  \includegraphics[width=\textwidth]{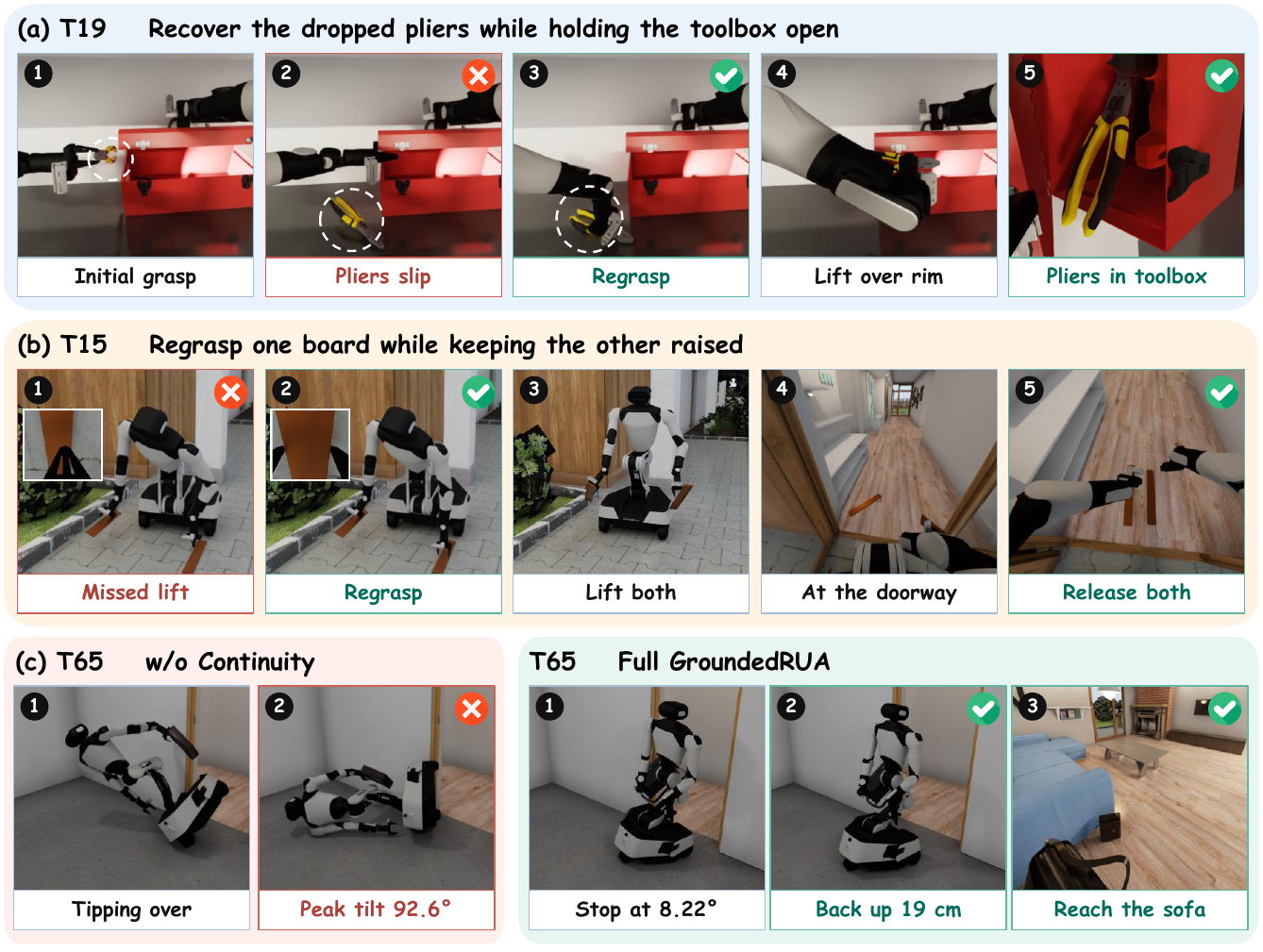}
  \caption{\textbf{Preserving progress during recovery.} (a)~In T19, the left hand regrasps the dropped pliers while the right holds the toolbox open. (b)~In T15, the left hand recovers a missed board lift (insets show the left wrist) while the right keeps the other board raised. (c)~In T65, \texttt{w/o Progress Continuity} tips over in a doorway ($92.6^\circ$ peak tilt), whereas Full GroundedRUA halts at an $8.22^\circ$ depth-based tilt estimate and backs up before entering. External views reconstruct logged poses.}
  \label{fig:recovery-trajectories}
\end{figure*}

\paragraph{Effect-aligned recovery, stall causes, and progress restoration.}
Immediately after grasping, GroundedRUA aligns retries with realized physical effects rather than arrival status~(Fig.~\ref{fig:analysis-ablation}c): when a reached lift fails to raise the object, the agent attempts a nearby regrasp within eight physical actions in 42.2\% of cases, 54 of 128, versus 1.5\% when the object rises as intended, 12 of 814, and 1.2\% when the arm stops short while the object still rises, 1 of 82. Across 28 matched tasks, 20 show higher regrasp rates on missed lifts, 8 tie, and 0 reverse, yielding a 41.0 percentage point gap. Over 6,553 incomplete single-arm moves, retrospective kinematics separates identical stall receipts into three balanced causes: 42.9\% unreachable from the prior posture, 33.9\% contact obstruction, and 23.1\% joint-limit or path bounds. Across 87 episodes with verifiable container geometry, 13.7\% of 241 sustained spatial relations later regress, 81.0\% of 42 regressions are restored, and 28.2\% of 71 solved runs recover an earlier placement; conversely, in a representative flower-arranging failure on instance~308, task~56, all four target predicates hold individually over time but never simultaneously, yielding $Q = 0.25$.

\paragraph{Qualitative recovery trajectories in BEHAVIOR-1K.}
Figure~\ref{fig:recovery-trajectories} illustrates how GroundedRUA combines local diagnosis with execution-level continuity across three representative tasks. In T19~(Fig.~\ref{fig:recovery-trajectories}a), the pliers slip during lifting while the right hand holds the toolbox lid open; GroundedRUA regrasps the pliers with the left hand without releasing the lid and completes placement inside the box. In T15~(Fig.~\ref{fig:recovery-trajectories}b), the left hand misses a board lift while the right hand already holds the second board; wrist-camera inspection confirms the missed lift, and the agent retries only the left arm before carrying both boards through the doorway. In T65~(Fig.~\ref{fig:recovery-trajectories}c), disabling progress continuity allows a blocked doorway drive to tip the chassis to $92.6^\circ$, whereas Full GroundedRUA halts automatically at an $8.22^\circ$ floor-tilt estimate, backs up 19\,cm, and delivers the bag to the sofa.

\begin{figure*}[!t]
  \centering
  \includegraphics[width=\textwidth]{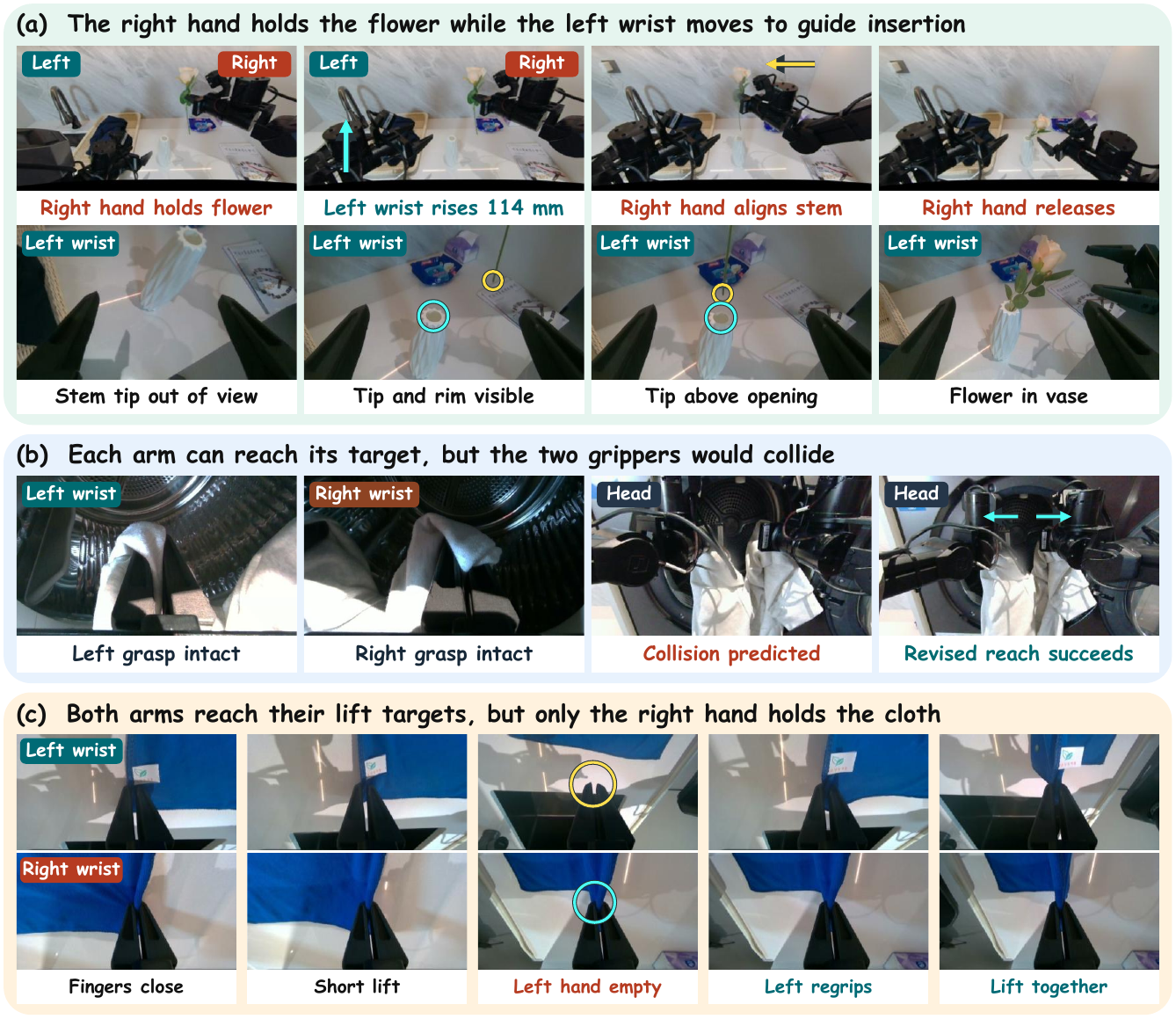}
  \caption{\textbf{Active observation and local corrections on Galaxea R1 Lite.} (a)~Each column pairs simultaneous head and left wrist views. Between the first two snapshots, the left gripper rises 114\,mm and the right gripper's position changes by 3.4\,mm. The right hand aligns the stem tip (yellow) with the rim (cyan). (b)~The first three views show the same stop. Both hands still hold the garment. The next command changes the gripper orientations and increases the lateral spacing of the targets from 151 to 195\,mm (arrows). Both arms reach the revised targets. (c)~The left wrist view is ambiguous at closure and after a short lift. In column three, the controller reports position errors of 1.53\,mm (left) and 1.54\,mm (right), but the left fingers are empty (yellow) and only the right holds the blue cloth (cyan).}
  \label{fig:real-feedback}
\end{figure*}

\paragraph{Fixed-context decision probes.}
Because observational recovery rates vary with task difficulty and slip severity across episodes, we directly test whether diagnostic feedback shifts next-step decisions under identical histories using 1,780 fixed-context probes across 120 stall points and 58 grasp-warning points, sampling five continuations per condition. Across 80 obstructed-stall points spanning 51 tasks combining contact and joint-limit stops, retaining retrospective kinematic diagnosis increases target-rerouting intent from 18.0\% to 23.5\%, a task-weighted gain of +6.41 pp ($p = 0.009$). Unreachable stalls show a directional rise in body-adjustment intent from 7.5\% to 12.5\%, and true grasp slips show a directional rise in immediate inspect-or-repair responses from 88.9\% to 93.2\%.

\subsection{Physical Robot Validation}
\label{sec:exp-generalization}

Beyond simulation, we validate the same local GroundedRUA framework zero-shot on two physical wheeled dual-arm humanoid robots: Galaxea R1 Lite and Unitree G1-D. Binding each platform's URDF kinematics, calibrated onboard cameras, and local motion primitives without policy training, demonstrations, or persistent 3D mapping, GroundedRUA completes multi-stage, long-horizon mobile manipulation tasks on both platforms while recovering from local execution deviations in real environments. Full rollout videos and qualitative demonstrations are available on our project website.

\paragraph{Closed-loop grounding and recovery on Galaxea R1 Lite.}
For lower per-turn latency on hardware, we switch to GPT-6.3-Astra while keeping the local interface unchanged. Figure~\ref{fig:real-feedback} shows the R1 Lite using the local checks and grasp safeguards from Figure~\ref{fig:method} during recovery. During flower insertion~(Fig.~\ref{fig:real-feedback}a), inactive-arm task-space hold~(Section~\ref{sec:method-continuity}) limits right-hand drift to 3.4\,mm while the left wrist rises 114\,mm to query local 3D coordinates of the stem tip and vase rim together. During bimanual garment loading~(Fig.~\ref{fig:real-feedback}b), pre-action feasibility grounding~(Section~\ref{sec:method-kinematics}) predicts finger interference before motion and halts the dual-arm command while preserving both grasps, prompting the agent to widen and reorient both targets. During bimanual cloth lifting~(Fig.~\ref{fig:real-feedback}c), both arms reach their targets within 1.6\,mm while only the right hand lifts the cloth, reproducing the reached-without-effect mismatch from Table~\ref{tab:motion-effect}; under continuity hold on the right arm, the agent verifies the missing effect and retries solely with the left hand. Appendix~\ref{app:real-traces} further examines posture adaptation, controller safeguards, opposite-wrist depth queries, emergent cuff-tucking strategies, and a continuous household run lasting 63\,min 38\,s.

\section{Related Work}
\label{sec:related}

\paragraph{From trained policies to generalist robot-use agents.}
Long-horizon manipulation has long been studied through learned policies, including generalist vision-language-action models~\citep{kim2024openvla,black2024pi0} and task-routed controllers trained on robot demonstrations. A complementary agentic line connects frozen foundation models to robot control, evolving from affordances, policy code, 3D value maps, and keypoint constraints~\citep{ahn2022saycan,liang2022code,huang2023voxposer,huang2024rekep} to recent robot-use agents (RUAs) that run multimodal or coding models directly in closed loops with a focus on coding harnesses, context management, and cross-episode skill discovery or self-evolution~\citep{qu2026roboharness,gao2026hexashell,chu2026openrua,yuan2026democratizing,lee2026robotuse,aspire2026}. In contrast, GroundedRUA studies zero-shot reliability for a single frozen foundation model without policy training, demonstrations, or cross-episode self-evolution, relying solely on onboard observations and local robot state.

\paragraph{Physically grounded interfaces for mobile manipulation.}
Grounding foundation models in mobile manipulation requires bridging high-level reasoning and physical execution. Modular open-vocabulary systems such as TidyBot~\citep{wu2023tidybot} and OK-Robot~\citep{liu2024okrobot} pair pretrained vision-language perception with fixed navigation and grasping pipelines, while visual prompting methods like PIVOT~\citep{nasiriany2024pivot} and MOKA~\citep{liu2024moka} project candidate actions or keypoints onto images for zero-shot spatial selection. On multi-room benchmarks such as BEHAVIOR-1K~\citep{li2023behavior} and RobotAgentBench~\citep{mao2026robotagentbench}, recent mobile manipulation RUAs further enrich the robot interface: MobileRUA~\citep{song2026mobilerua} integrates online TSDF mapping, reachability masks, and demonstration-derived priors, whereas CARIO~\citep{cario2026} pairs coding-agent execution with RGB-D localization, pre-action reach checks, and wrist-camera empty grasp recovery. Departing from persistent world modeling, fixed pipelines, and demonstration priors, GroundedRUA operates strictly from onboard observations and local robot state across all 100 BEHAVIOR-1K tasks, reusing one local kinematic solver both before acting and retrospectively after stalls alongside automatic execution-level progress continuity.

\paragraph{Execution monitoring, diagnosis, and selective recovery.}
Sustaining long-horizon execution also connects closely to closed-loop failure detection and recovery. Early work incorporates scene feedback or multimodal summaries into replanning~\citep{huang2022inner,liu2023reflect}, while recent methods introduce semantic commitment checks, learned world-model verification, and selective repair~\citep{zhao2026commitflow,liu2026checkvla,zeng2026reenvision}. However, these approaches generally rely on predefined task stages, learned verifiers or world models, or dedicated recovery modules. GroundedRUA instead pairs lightweight, deterministic physical computation with execution-level safeguards so a frozen model can diagnose incomplete motions and repair missing physical effects without scripted recovery pipelines.

\section{Discussion and Limitations}
\label{sec:discussion}

\paragraph{Complementary roles of reasoning models and local physical interfaces.}
Our controlled ablations highlight a clear division of labor over long horizons. Even a frontier reasoning model reaches only 30.0\% completion on an ungrounded RGB-and-status interface, whereas pairing it with action-level grounding and execution-level progress continuity reaches 75.0\% at matched inference volume. Action-level grounding suppresses futile stalled arm motions, while progress continuity prevents blocked drives, chassis tipping, and disturbed placements from erasing prior work. As foundation models strengthen at visual reasoning, the primary bottleneck therefore shifts from open-loop planning toward lightweight physical grounding and local safeguards that preserve accumulated progress across coupled steps.

\paragraph{Limitations.}
First, 14 of 100 BEHAVIOR-1K tasks still fail on single-attempt rollouts across all three public instances (9 under Pass@2), primarily involving fine deformable manipulation, occluded multi-step state tracking, or maintaining multiple coupled predicates simultaneously. Second, GroundedRUA assumes calibrated local kinematics and onboard RGB-D sensing, and its turn-by-turn execution loop complements rather than replaces specialized high-frequency controllers for highly dynamic or contact-rich dexterous skills. Third, running a frontier reasoning model turn by turn over hundreds of physical interactions incurs substantial wall-clock latency, as seen in our 64-minute multi-objective physical run; reducing execution time through adaptive reasoning effort, faster models, or asynchronous control remains an important direction for real-time deployment.

\section{Conclusion}
\label{sec:conclusion}

We investigated why generalist robot-use agents can complete long-horizon physical tasks despite frequent local motion deviations. Across 300 BEHAVIOR-1K episodes, we showed that reliable completion routinely coexists with incomplete arm motions, that controller arrival diverges bidirectionally from realized object effects, and that effective recovery targets the missing physical effect rather than binary motion flags. Grounded in these findings, we introduced GroundedRUA, a local, map-free, training-free robot-use agent that pairs a frozen foundation model with on-demand feasibility grounding, retrospective kinematic deviation diagnosis, and automatic progress continuity. Evaluated zero-shot without demonstrations or persistent maps, GroundedRUA achieves 70.7\% completion and 0.809 mean progress across 300 BEHAVIOR-1K episodes, reaching 78.0\% Pass@2 and 0.872 mean progress with a second independent rollout, and improves same-effort 100-task completion over MobileRUA by 21.0 percentage points. Controlled ablations at matched inference cost and 1,780 fixed-context probes show complementary contributions across our physical grounding loop: removing action-level grounding and progress continuity jointly drops 20-task completion from 75.0\% to 30.0\% while multiplying stalled arm motions and sustained navigation stalls, confirming that lightweight local physical grounding enables frozen foundation models to sustain reliable long-horizon robot use across simulation and physical wheeled dual-arm robots.


%

\bibliography{references}

\begin{thebibliography}{31}
\providecommand{\natexlab}[1]{#1}
\providecommand{\url}[1]{\texttt{#1}}
\expandafter\ifx\csname urlstyle\endcsname\relax
  \providecommand{\doi}[1]{doi: #1}\else
  \providecommand{\doi}{doi: \begingroup \urlstyle{rm}\Url}\fi

\bibitem[Ahn et~al.(2023)Ahn, Brohan, Brown, Chebotar, Cortes, David, Finn, Fu,
  Gopalakrishnan, Hausman, et~al.]{ahn2022saycan}
Ahn, M., Brohan, A., Brown, N., Chebotar, Y., Cortes, O., David, B., Finn, C.,
  Fu, C., Gopalakrishnan, K., Hausman, K., et~al.
\newblock Do as i can, not as i say: Grounding language in robotic affordances.
\newblock In \emph{Conference on Robot Learning (CoRL)}, pp.\  287--318. PMLR,
  2023.

\bibitem[Black et~al.(2024)Black, Brown, Driess, Esmail, Equi, Finn, Fusai,
  Groom, Hausman, Ichter, Jakubczak, Jones, Ke, Levine, Li-Bell, Mothukuri,
  Nair, Pertsch, Shi, Tanner, Vuong, Walling, Wang, and
  Zhilinsky]{black2024pi0}
Black, K., Brown, N., Driess, D., Esmail, A., Equi, M., Finn, C., Fusai, N.,
  Groom, L., Hausman, K., Ichter, B., Jakubczak, S., Jones, T., Ke, L., Levine,
  S., Li-Bell, A., Mothukuri, M., Nair, S., Pertsch, K., Shi, L.~X., Tanner,
  J., Vuong, Q., Walling, A., Wang, H., and Zhilinsky, U.
\newblock $\pi_0$: A vision-language-action flow model for general robot
  control.
\newblock \emph{arXiv preprint arXiv:2410.24164}, 2024.

\bibitem[Chu et~al.(2026)Chu, Barr, Le~Goues, O'Hearn, Harman, Sarro, and
  Ye]{chu2026openrua}
Chu, Z., Barr, E.~T., Le~Goues, C., O'Hearn, P., Harman, M., Sarro, F., and Ye,
  H.
\newblock {OpenRUA}: Robot-use agents are zero-shot visuomotor policies.
\newblock \emph{arXiv preprint arXiv:2610.02459}, 2026.

\bibitem[Gao et~al.(2026)Gao, Zeng, Zhou, Ge, Shangguan, Wang, Wan, Zheng, Zhu,
  Li, Wu, Wang, He, Jia, Wu, and He]{gao2026hexashell}
Gao, H., Zeng, J., Zhou, A., Ge, S., Shangguan, X., Wang, Y., Wan, Y., Zheng,
  Z., Zhu, J., Li, X., Wu, D., Wang, Y., He, L., Jia, Z., Wu, S., and He, X.
\newblock {HexaShell}: A universal harness for robot coding agents in
  simulation and the real world.
\newblock \emph{arXiv preprint arXiv:2610.23479}, 2026.

\bibitem[Han et~al.(2026)Han, Zhou, Huang, Orsingher, Li, and
  Lu]{han2026mixture}
Han, W., Zhou, Z., Huang, G., Orsingher, M., Li, J., and Lu, H.
\newblock Mixture of policies: Routing generalist, specialist, and
  self-improving policies for {BEHAVIOR-1K} 2026.
\newblock \emph{arXiv preprint arXiv:2612.00939}, 2026.

\bibitem[He et~al.(2026)He, Ye, Wei, Xiao, Zhang, Wei, Qi, and Xiao]{he2026wam}
He, Y., Ye, J., Wei, X., Xiao, W., Zhang, G., Wei, G., Qi, X., and Xiao, R.
\newblock {WAM} is capable in {BEHAVIOR-1K}: The 2nd-place solution to the 2026
  {BEHAVIOR} challenge.
\newblock \emph{arXiv preprint arXiv:2611.13818}, 2026.

\bibitem[Huang et~al.(2023{\natexlab{a}})Huang, Wang, Zhang, Li, Wu, and
  Fei-Fei]{huang2023voxposer}
Huang, W., Wang, C., Zhang, R., Li, Y., Wu, J., and Fei-Fei, L.
\newblock {VoxPoser}: Composable {3D} value maps for robotic manipulation with
  language models.
\newblock In \emph{Conference on Robot Learning (CoRL)}, volume 229, pp.\
  540--562. PMLR, 2023{\natexlab{a}}.

\bibitem[Huang et~al.(2023{\natexlab{b}})Huang, Xia, Xiao, Chan, Liang,
  Florence, Zeng, Tompson, Mordatch, Chebotar, Sermanet, Jackson, Brown, Luu,
  Levine, Hausman, and Ichter]{huang2022inner}
Huang, W., Xia, F., Xiao, T., Chan, H., Liang, J., Florence, P., Zeng, A.,
  Tompson, J., Mordatch, I., Chebotar, Y., Sermanet, P., Jackson, T., Brown,
  N., Luu, L., Levine, S., Hausman, K., and Ichter, B.
\newblock {Inner Monologue}: Embodied reasoning through planning with language
  models.
\newblock In \emph{Conference on Robot Learning (CoRL)}, volume 205, pp.\
  1769--1782. PMLR, 2023{\natexlab{b}}.

\bibitem[Huang et~al.(2024)Huang, Wang, Li, Zhang, and Fei-Fei]{huang2024rekep}
Huang, W., Wang, C., Li, Y., Zhang, R., and Fei-Fei, L.
\newblock {ReKep}: Spatio-temporal reasoning of relational keypoint constraints
  for robotic manipulation.
\newblock In \emph{Conference on Robot Learning (CoRL)}, 2024.

\bibitem[{Huawei Noah EAI Team}(2026)]{huawei2026hiphys}
{Huawei Noah EAI Team}.
\newblock Scaling by structure: What forms can scaling take in embodied {AI}?,
  2026.
\newblock URL \url{https://behavior1k-champion.com/}.

\bibitem[Jin et~al.(2026)Jin, Yu, Chen, Jia, Liu, Wang, Qian, Zhang, Xu, Zhang,
  Fu, Yue, and Guo]{cario2026}
Jin, H., Yu, H., Chen, W., Jia, H., Liu, C., Wang, C., Qian, Z., Zhang, Y., Xu,
  F., Zhang, D., Fu, P., Yue, Y., and Guo, X.
\newblock {CARIO}: Coding agents for long-horizon mobile manipulation.
\newblock \emph{arXiv preprint arXiv:2612.10357}, 2026.

\bibitem[Kim et~al.(2024)Kim, Pertsch, Karamcheti, Xiao, Balakrishna, Nair,
  Rafailov, Foster, Lam, Sanketi, Vuong, Kollar, Burchfiel, Tedrake, Sadigh,
  Levine, Liang, and Finn]{kim2024openvla}
Kim, M.~J., Pertsch, K., Karamcheti, S., Xiao, T., Balakrishna, A., Nair, S.,
  Rafailov, R., Foster, E., Lam, G., Sanketi, P., Vuong, Q., Kollar, T.,
  Burchfiel, B., Tedrake, R., Sadigh, D., Levine, S., Liang, P., and Finn, C.
\newblock {OpenVLA}: An open-source vision-language-action model.
\newblock In \emph{Conference on Robot Learning (CoRL)}, 2024.

\bibitem[Larchenko et~al.(2026)Larchenko, Zarin, Nair, Manney, Kleban, Kiefer,
  and Yodaiken]{larchenko2026one}
Larchenko, I., Zarin, G., Nair, A., Manney, K., Kleban, V., Kiefer, M., and
  Yodaiken, A.
\newblock One policy for 100 household tasks: Our solution for the 2026
  {BEHAVIOR} challenge.
\newblock \emph{arXiv preprint arXiv:2611.14432}, 2026.

\bibitem[Lee et~al.(2026)Lee, Baek, Kim, Jeon, Kim, Kim, and
  Kwak]{lee2026robotuse}
Lee, J., Baek, I., Kim, S., Jeon, S., Kim, M., Kim, B., and Kwak, N.
\newblock {RobotUse}: Allocating computation, context, and decisions.
\newblock \emph{arXiv preprint arXiv:2610.04929}, 2026.

\bibitem[Li et~al.(2023)Li, Zhang, Wong, Gokmen, Srivastava,
  Mart{\'\i}n-Mart{\'\i}n, Wang, Levine, Lingelbach, Sun,
  et~al.]{li2023behavior}
Li, C., Zhang, R., Wong, J., Gokmen, C., Srivastava, S.,
  Mart{\'\i}n-Mart{\'\i}n, R., Wang, C., Levine, G., Lingelbach, M., Sun, J.,
  et~al.
\newblock {BEHAVIOR-1K}: A benchmark for embodied {AI} with 1,000 everyday
  activities and realistic simulation.
\newblock In \emph{Conference on Robot Learning (CoRL)}, pp.\  80--93. PMLR,
  2023.

\bibitem[Liang et~al.(2026)Liang, Chen, Li, Huang, Sun, Yin, Lai, Feng, Jia,
  and Zhang]{liang2026agentic}
Liang, C., Chen, K., Li, F., Huang, S., Sun, Y., Yin, Z., Lai, J., Feng, H.,
  Jia, C., and Zhang, Z.
\newblock Toward the era of agentic embodied intelligence.
\newblock \emph{arXiv preprint arXiv:2611.09124}, 2026.

\bibitem[Liang et~al.(2023)Liang, Huang, Xia, Xu, Hausman, Ichter, Florence,
  and Zeng]{liang2022code}
Liang, J., Huang, W., Xia, F., Xu, P., Hausman, K., Ichter, B., Florence, P.,
  and Zeng, A.
\newblock Code as policies: Language model programs for embodied control.
\newblock In \emph{IEEE International Conference on Robotics and Automation
  (ICRA)}, 2023.

\bibitem[Liu et~al.(2024{\natexlab{a}})Liu, Fang, Abbeel, and
  Levine]{liu2024moka}
Liu, F., Fang, K., Abbeel, P., and Levine, S.
\newblock {MOKA}: Open-world robotic manipulation through mark-based visual
  prompting.
\newblock In \emph{Robotics: Science and Systems (RSS)}, 2024{\natexlab{a}}.

\bibitem[Liu et~al.(2024{\natexlab{b}})Liu, Orru, Vakil, Paxton, Shafiullah,
  and Pinto]{liu2024okrobot}
Liu, P., Orru, Y., Vakil, J., Paxton, C., Shafiullah, N. M.~M., and Pinto, L.
\newblock {OK-Robot}: What really matters in integrating open-knowledge models
  for robotics.
\newblock In \emph{Robotics: Science and Systems (RSS)}, 2024{\natexlab{b}}.

\bibitem[Liu et~al.(2026)Liu, Sun, Chao, Yang, Xie, Zhang, Li, Tang, Chen,
  Zhang, and Ding]{liu2026checkvla}
Liu, Y., Sun, P., Chao, X., Yang, Z., Xie, Y., Zhang, L., Li, S., Tang, C.,
  Chen, F., Zhang, X.-P., and Ding, W.
\newblock {CheckVLA}: Execution-time verification with action-conditioned world
  model for long-horizon mobile manipulation.
\newblock \emph{arXiv preprint arXiv:2607.26789}, 2026.

\bibitem[Liu et~al.(2023)Liu, Bahety, and Song]{liu2023reflect}
Liu, Z., Bahety, A., and Song, S.
\newblock {REFLECT}: Summarizing robot experiences for failure explanation and
  correction.
\newblock In \emph{Conference on Robot Learning (CoRL)}, volume 229, pp.\
  3468--3484. PMLR, 2023.

\bibitem[Lu et~al.(2026)Lu, Wu, Kou, Lin, Fu, Xiao, Mandlekar, Xu, Shi,
  Goldberg, Chen, Chowdhury, Kautz, Zhu, Fan, and Wang]{aspire2026}
Lu, R., Wu, Y., Kou, E., Lin, H., Fu, L., Xiao, W., Mandlekar, A., Xu, Y., Shi,
  G., Goldberg, K., Chen, A., Chowdhury, M., Kautz, J., Zhu, Y., Fan, L.~J.,
  and Wang, G.
\newblock {ASPIRE}: Agentic {/Skills} discovery for robotics.
\newblock \emph{arXiv preprint arXiv:2607.00272}, 2026.

\bibitem[Mao et~al.(2026)Mao, Cao, He, Xu, Yan, Jin, Zhang, Tang, Jin, Liu,
  Shao, Huang, Nan, Han, Xi, Xu, Liang, Zhu, Wu, Wang, Huang, Zou, Zhu, Zhou,
  and Huang]{mao2026robotagentbench}
Mao, L., Cao, J., He, L., Xu, W., Yan, Y., Jin, H., Zhang, Z., Tang, J., Jin,
  S., Liu, Z., Shao, Y., Huang, J., Nan, F., Han, R., Xi, Z., Xu, Z., Liang,
  S., Zhu, S., Wu, W., Wang, X., Huang, Y., Zou, X., Zhu, G., Zhou, K., and
  Huang, B.
\newblock {RobotAgentBench}: Towards open-world robot autonomy.
\newblock \emph{arXiv preprint arXiv:2610.34649}, 2026.

\bibitem[Nasiriany et~al.(2024)Nasiriany, Xia, Yu, Xiao, Liang, Dasgupta, Xie,
  Driess, Wahid, Xu, Vuong, Zhang, Lee, Lee, Xu, Kirmani, Zhu, Zeng, Hausman,
  Heess, Finn, Levine, and Ichter]{nasiriany2024pivot}
Nasiriany, S., Xia, F., Yu, W., Xiao, T., Liang, J., Dasgupta, I., Xie, A.,
  Driess, D., Wahid, A., Xu, Z., Vuong, Q., Zhang, T., Lee, T.-W.~E., Lee,
  K.-H., Xu, P., Kirmani, S., Zhu, Y., Zeng, A., Hausman, K., Heess, N., Finn,
  C., Levine, S., and Ichter, B.
\newblock {PIVOT}: Iterative visual prompting elicits actionable knowledge for
  {VLMs}.
\newblock In \emph{International Conference on Machine Learning (ICML)}, 2024.

\bibitem[{OpenAI}(2026)]{openai2026voyager}
{OpenAI}.
\newblock Introducing {OpenAI Voyager}, 2026.
\newblock URL \url{https://openai.com/index/voyager/}.

\bibitem[Qu et~al.(2026)Qu, Jiang, Liu, Chen, and Zhang]{qu2026roboharness}
Qu, B., Jiang, X., Liu, Z., Chen, W., and Zhang, B.
\newblock {RoboHarness}: Minimal coding harness, general robot agents.
\newblock \emph{arXiv preprint arXiv:2610.14018}, 2026.

\bibitem[Song et~al.(2026)Song, Wang, Yu, Chen, He, Song, Chen, Qin, Fan, Tang,
  Niu, Huang, Li, Luo, Zhang, Ma, and Gao]{song2026mobilerua}
Song, Z., Wang, Y., Yu, Q., Chen, Y., He, M., Song, W., Chen, H., Qin, Y., Fan,
  L., Tang, H., Niu, L., Huang, S., Li, H., Luo, P., Zhang, J., Ma, S., and
  Gao, W.
\newblock {MobileRUA}: An agent framework for household mobile manipulation.
\newblock \emph{arXiv preprint arXiv:2612.14377}, 2026.

\bibitem[Wu et~al.(2023)Wu, Antonova, Kan, Lepert, Zeng, Song, Bohg,
  Rusinkiewicz, and Funkhouser]{wu2023tidybot}
Wu, J., Antonova, R., Kan, A., Lepert, M., Zeng, A., Song, S., Bohg, J.,
  Rusinkiewicz, S., and Funkhouser, T.
\newblock {TidyBot}: Personalized robot assistance with large language models.
\newblock In \emph{IEEE/RSJ International Conference on Intelligent Robots and
  Systems (IROS)}, 2023.

\bibitem[Yuan et~al.(2026)Yuan, Zuo, Huang, Zhang, Park, Yang, Zhang, Chen,
  Ouyang, He, Lv, Wu, Liu, Zhao, Luo, Li, Qian, Ge, Gao, Yang, Deng, Xu, Huang,
  Zhou, Xu, Liu, Abbeel, and Ding]{yuan2026democratizing}
Yuan, J., Zuo, Y., Huang, X., Zhang, W., Park, K., Yang, J., Zhang, T., Chen,
  R., Ouyang, Y., He, B., Lv, X., Wu, H., Liu, J., Zhao, J., Luo, T., Li, H.,
  Qian, C., Ge, J., Gao, H.-a., Yang, K., Deng, J., Xu, Q., Huang, S., Zhou,
  B., Xu, M., Liu, Z., Abbeel, P., and Ding, N.
\newblock Democratizing robot-use agents: A unified harness with open models.
\newblock \emph{arXiv preprint arXiv:2611.01560}, 2026.

\bibitem[Zeng et~al.(2026)Zeng, Huang, Lu, Yuan, and Wang]{zeng2026reenvision}
Zeng, X., Huang, X., Lu, Y., Yuan, W., and Wang, H.
\newblock {ReEnvision}: Future-guided selective action repair for long-horizon
  manipulation.
\newblock \emph{arXiv preprint arXiv:2610.17977}, 2026.

\bibitem[Zhao et~al.(2026)Zhao, Feng, Yuan, Yang, Wang, Xiao, Ma, Zhang, and
  Cheng]{zhao2026commitflow}
Zhao, Z., Feng, Y., Yuan, J., Yang, Y., Wang, C., Xiao, H., Ma, J., Zhang, H.,
  and Cheng, C.
\newblock {CommitFlow}: Semantic commitment verification and local correction
  for long-horizon robot manipulation {VLA} execution.
\newblock \emph{arXiv preprint arXiv:2609.21908}, 2026.

\end{thebibliography}
\bibliographystyle{icml2027}

\newpage
\appendix
\onecolumn
\renewcommand{\thetable}{S\arabic{table}}
\setcounter{table}{0}
\renewcommand{\thefigure}{S\arabic{figure}}
\setcounter{figure}{0}
\section*{\Large Appendix}
\begin{figure}[!ht]
  \centering
  \includegraphics[width=0.95\linewidth]{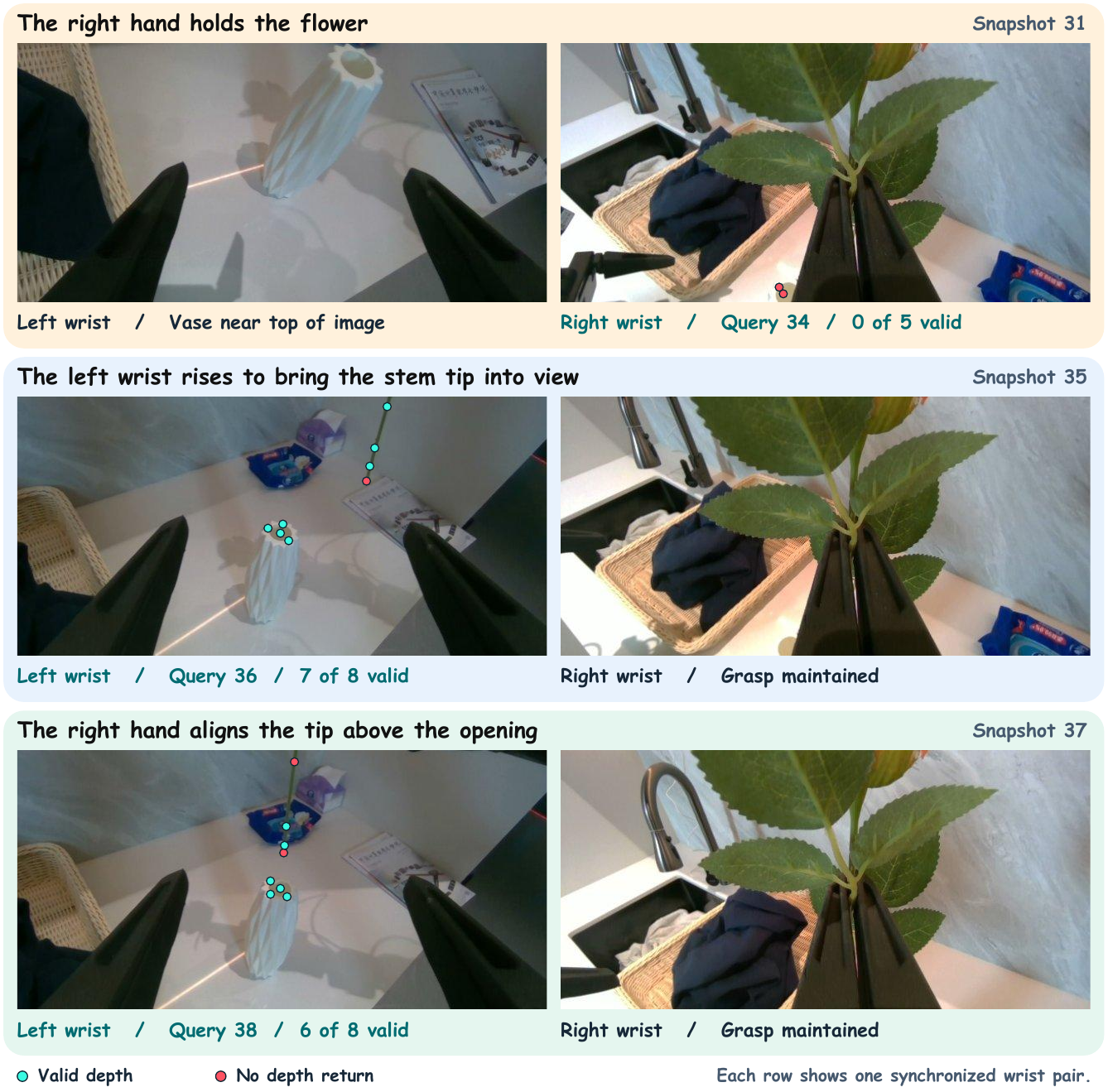}
  \vspace{-1mm}
  \caption{\textbf{Paired wrist views during flower insertion.} Each row shows one synchronized wrist snapshot. At tool call~34, none of five queried pixels in the right wrist image returns depth. After the left wrist rises, seven of eight queried pixels in its view return depth at tool call~36, before the right hand aligns the stem at tool call~37. A second left-wrist query on updated pixels returns six of eight valid samples at tool call~38, prior to lowering the stem at tool call~39.}
  \label{fig:real-stem}
\end{figure}

\vspace{-1mm}
{\small
\noindent\textbf{Contents}
\begin{itemize}
  \setlength{\itemsep}{1pt}\setlength{\parskip}{0pt}\setlength{\parsep}{0pt}
  \item \hyperref[app:details]{\textbf{Appendix~\ref{app:details}. Additional Implementation and Evaluation Details}}
  \begin{itemize}
    \setlength{\itemsep}{0.5pt}\setlength{\parskip}{0pt}\setlength{\parsep}{0pt}
    \item \hyperref[app:schemas]{A.1. Tool Interface and Execution Tolerances} (Tables~\ref{tab:tool-summary}--\ref{tab:config-mapping})
    \item \hyperref[app:stats-audits]{A.2. Statistical Testing, Trajectory Audits, and Open Release}
  \end{itemize}
  \item \hyperref[app:real-traces]{\textbf{Appendix~\ref{app:real-traces}. Physical Robot Execution Traces}}
  \begin{itemize}
    \setlength{\itemsep}{0.5pt}\setlength{\parskip}{0pt}\setlength{\parsep}{0pt}
    \item \hyperref[app:physical-checks]{B.1. How Physical Feedback Changes the Next Action} (Figs.~\ref{fig:real-posture}--\ref{fig:real-safeguards})
    \item \hyperref[app:local-actions]{B.2. Active Observation and Local Recovery} (Figs.~\ref{fig:real-stem}--\ref{fig:real-cuffs})
    \item \hyperref[app:continuous]{B.3. Continuous Household Run} (Figs.~\ref{fig:real-run1}--\ref{fig:real-run4})
  \end{itemize}
\end{itemize}
}
\vspace{1mm}

\section{Additional Implementation and Evaluation Details}
\label{app:details}

\subsection{Tool Interface and Execution Tolerances}
\label{app:schemas}

\paragraph{Coordinate convention, observations, and execution boundary.}
All local observations and commands are expressed in the instantaneous \texttt{robot\_base} frame at capture or action start ($+x$ forward, $+y$ left, $+z$ up), with positions in meters, orientations in fixed-axis XYZ Euler radians, and normalized gripper openings in $[0, 1]$ ($0$ closed, $1$ open). Physical action replies attach RGB images only (head and wrists for arm actions; head view for base and torso moves) together with local proprioceptive state and execution receipts. When 3D geometry is needed, the agent calls \texttt{capture\_scene} (zero simulation steps) to freeze aligned RGB, depth, and camera calibration into an immutable \texttt{snapshot\_id}, which is then queried by \texttt{zoom}, \texttt{locate}, or \texttt{measure} (using local onboard SAM~3 segmentation on the captured RGB-D frame). Zero-step queries and \texttt{dry\_run} previews never advance physics, physical actions advance control steps, and automatic post-action diagnostics attach directly to receipts at zero step cost.

\paragraph{Evaluation configuration.}
Across BEHAVIOR-1K evaluations, all episodes run with \texttt{seed=0}, frozen GPT-6.2-Sol (Medium or Max), and no task-specific state machines. Table~\ref{tab:tool-summary} lists the complete local tool interface and Table~\ref{tab:config-mapping} summarizes execution parameters and tolerances shared across all 100 tasks.

\begin{table}[!ht]
  \caption{\textbf{GroundedRUA local tool interface in the \texttt{robot\_base} frame.} Zero-step queries read or analyze onboard RGB-D snapshots without stepping physics; physical actions advance control steps; automatic feedback attaches directly to action receipts.}
  \label{tab:tool-summary}
  \vskip 0.05in
  {\setlength{\tabcolsep}{3.8pt}\renewcommand{\arraystretch}{1.15}\centering\scriptsize
  \begin{tabularx}{\textwidth}{@{}>{\raggedright\arraybackslash}p{2.05cm}llX@{}}
    \toprule
    Category & Tool & Timing & Inputs, local computation, and returned outputs \\
    \midrule
    \multirow{2}{2.05cm}{State \& capture} & \texttt{view\_env\_state} & 0 steps & Reads latest RGB and proprioceptive records without capturing depth or stepping physics \\
    & \texttt{capture\_scene} & 0 steps & Freezes synchronized RGB, depth, and calibration into an immutable \texttt{snapshot\_id} \\
    \midrule
    \multirow{4}{2.05cm}{Visual \& 3D geometry} & \texttt{zoom} & 0 steps & Crops a snapshot region (up to $8\times$, 768\,px long side) and overlays a labeled pixel grid \\
    & \texttt{locate} & 0 steps & Projects 1--4 pixels (\texttt{pixels}), an onboard SAM~3 mask (\texttt{segment}), or multi-view RGB rays (\texttt{triangulate}) into 3D \texttt{robot\_base} coordinates \\
    & \texttt{measure} & 0 steps & Runs text-prompted onboard SAM~3 segmentation plus calibrated depth ($\ge 16$ valid points) to return object center, top, 3D extents, footprint axes, and height \\
    \midrule
    \multirow{2}{2.05cm}{Feasibility preview} & \texttt{move(dry\_run=true)} & 0 steps & Evaluates local $\mathrm{IK}_{\text{arm}}$ and coupled $\mathrm{IK}_{\text{coupled}}$ from current joints; returns reachability, pose residuals, near-limit joints, candidate torso posture, and step estimate \\
    & \texttt{drive(dry\_run=true)} & 0 steps & Simulates planar displacement to report predicted final base pose and drive duration \\
    \midrule
    \multirow{5}{2.05cm}{Manipulation} & \texttt{move} & Action & Single- or dual-arm absolute targets $[x,y,z,\text{roll},\text{pitch},\text{yaw}]$ with \texttt{profile} (\texttt{standard}, \texttt{approach}, or \texttt{precision}), optional tolerance overrides, \texttt{max\_steps} ($\le 120$), and \texttt{contact}/\texttt{gentle} flags; inactive arm holds task-space pose \\
    & \texttt{arc} & Action & Sweeps a grasped handle along a circular arc (\texttt{center}, \texttt{axis}, $|\theta| \le \pi$) in $\le 0.15$\,rad segments; supports \texttt{contact} and \texttt{gentle} while holding gripper command \\
    & \texttt{grasp}, \texttt{release} & Action & Closes or opens selected grippers (default 6 steps); \texttt{release} adds conditional straight-line arm retreat (\texttt{retreat\_m}) opposite the approach axis \\
    & \texttt{hold} & Action & Advances 1--40 physics steps while maintaining current arm poses and gripper commands \\
    \midrule
    \multirow{3}{2.05cm}{Mobility \& lifecycle} & \texttt{drive} & Action & Local holonomic displacement (\texttt{forward\_m}, \texttt{left\_m}, \texttt{turn\_rad}) or floor pivot (\texttt{about}), optional \texttt{gentle}; guarded by blockage and tilt stops \\
    & \texttt{set\_trunk} & Action & Bounded torso joint move (4 joints on R1 Pro) \\
    & \texttt{finish} & Action & Terminates the episode \\
    \midrule
    \multirow{2}{2.05cm}{Automatic feedback} & Retrospective IK & Automatic & Triggered on incomplete \texttt{move}; re-runs $\mathrm{IK}_{\text{arm}}$/$\mathrm{IK}_{\text{coupled}}$ from saved $x_{t^-}$ to attribute reach limit, joint/coupled bound, or external contact obstruction \\
    & Grasp-loss monitor & Automatic & Triggered after non-grasp/non-release actions when a closed gripper collapses from held to empty; emits a wrist-camera verification cue \\
    \bottomrule
  \end{tabularx}\par}
\end{table}

\begin{table}[!ht]
  \caption{\textbf{Execution parameters, arrival tolerances, and safety thresholds.} System guards and default profiles are shared across all 100 BEHAVIOR-1K tasks; where noted, the model may select profiles or override motion tolerances within fixed bounds.}
  \label{tab:config-mapping}
  \vskip 0.05in
  {\setlength{\tabcolsep}{4.0pt}\renewcommand{\arraystretch}{1.15}\centering\scriptsize
  \begin{tabularx}{\textwidth}{@{}llX@{}}
    \toprule
    Mechanism / parameter & Value or rule & Scope and trigger behavior \\
    \midrule
    Arm profile: \texttt{standard} (default) & 40\,mm step; 30\,mm pos.; 0.10\,rad ori. & Default \texttt{move} arrival tolerances and waypoint increment \\
    Arm profile: \texttt{approach} & 40\,mm step; 20\,mm pos.; 0.05\,rad ori. & Tighter alignment profile near handles, rims, and openings \\
    Arm profile: \texttt{precision} & 10\,mm step; 5\,mm pos.; 0.05\,rad ori. & Fine placement and insertion profile \\
    Model-selectable arm overrides & Pos.\ $[1, 100]$\,mm; ori.\ $[0.02, 0.50]$\,rad & Optional per-call overrides; \texttt{gentle=true} scales step by $0.5\times$; \texttt{max\_steps} $\le 120$; \texttt{arc} segments $\le 0.15$\,rad \\
    Arm stall detection & Window $\ge 4$ control steps & Stops \texttt{move} when pos./ori.\ improvement stays $\le 10\%$ of active tolerances (bypassed when \texttt{contact=true}) \\
    URDF FK startup check & $\le 5$\,mm pos., $\le 0.02$\,rad ori. & Startup verification enabling local IK previews and retrospective diagnosis \\
    Base drive speed \& arrival & 0.25\,m/s, 0.50\,rad/s; 20\,mm / 0.03\,rad & Normal limits (\texttt{gentle}: 0.12\,m/s, 0.25\,rad/s) and odometry arrival bounds \\
    Base blockage stop (\texttt{base\_stall\_stop}) & $< 50\%$ speed for 5 ticks (after 10) & Immediate braking tick when projected base progress stalls against obstacles \\
    Base tilt stop (\texttt{drive\_tilt\_stop}) & $\theta_{\max} = 8.0^\circ$, or $+5.0^\circ$ over start & Fits floor plane from head depth; uses $+5.0^\circ$ offset when starting tilted so backing out remains possible \\
    Grasp-loss cue (Eq.~\ref{eq:slip}) & $\tau_c = \tau_e = 0.03$; $\tau_h = 0.05$ & Flags collapse from $g_{t-1} > 0.05$ to $g_t \le 0.03$ under closed command ($c \le 0.03$) \\
    Release retreat (\texttt{release\_retreat}) & Default 80\,mm (0 to stay) & Straight retreat after completed opening; skipped if downward or opening incomplete \\
    Hold controls (Eq.~\ref{eq:continuity}) & $T_t^{\text{ref},\bar{k}} = T_{t^-}^{\bar{k}}$; persistent $c_{t^-}^k$ & Stabilizes inactive arm during single-arm \texttt{move} and retains grasp command during base/torso moves \\
    \bottomrule
  \end{tabularx}\par}
\end{table}

\subsection{Statistical Testing, Trajectory Audits, and Open Release}
\label{app:stats-audits}

\paragraph{Paired statistical testing.}
To construct S20 without selecting on task outcomes, we first define a 50-task mechanism-coverage pool (S50) from the 100 BEHAVIOR-1K tasks based on the occurrence of reach constraints, arm stalls, and grasp-loss cues in baseline trajectories (independent of task success or progress $Q$), apply a fixed random shuffle (\texttt{seed=20261215}, placing pilot task T26 first), and take the first 20 tasks on instance~301 (\texttt{seed=0}): T01, T02, T03, T07, T08, T10, T23, T25, T26, T33, T43, T47, T48, T52, T53, T56, T59, T65, T67, and T71. Comparisons in Table~\ref{tab:ablation-main} use exact two-sided McNemar tests for binary SR, exact paired permutation tests for mean $Q$, and Holm-corrected paired permutation tests for process metrics. Relative to \texttt{Minimal RGB w/o Continuity}, Full GroundedRUA improves SR by +45.0\,pp ($p = 0.0039$), mean $Q$ by +0.265 ($p = 0.0007$), and stalled arm reaches by $-69.8\%$ ($p = 2\times 10^{-5}$) at matched token volume ($p = 0.90$).

\paragraph{Trajectory audit checks and open release.}
The bidirectional mismatch between controller arrival status and lift outcomes in Table~\ref{tab:motion-effect} holds under stricter 30-step persistence (40.4\% of incomplete lifts still achieve lasting lift) and across 2\,cm to 5\,cm lift thresholds. Offline hand-frame pose audits in Section~\ref{sec:exp-anatomy} cover the 299 of 300 episodes with complete native pose logs (one episode had an incomplete pose dump) using a 0.03 normalized gripper-opening threshold, and offline container-geometry checks match the official grader on 98.3\% of terminal conditions. All episode trajectories, native logs, and evaluation scripts will be publicly released.

\clearpage
\section{Physical Robot Execution Traces}
\label{app:real-traces}

This section presents zero-shot real-robot traces on Galaxea R1 Lite with GPT-6.3-Astra using the same local \texttt{robot\_base} interface, bound to its URDF (three torso joints) with hardware checks for bimanual finger clearance, a 0.50\,rad per-joint automatic torso-assist cap, and \texttt{held\_length\_m} depth filtering in \texttt{locate}. We examine posture adaptation and safeguards (Appendix~\ref{app:physical-checks}), opposite-wrist observation and cloth recovery (Appendix~\ref{app:local-actions}), and an uninterrupted 63-minute run (Appendix~\ref{app:continuous}); numbered indices denote per-run sequential tool calls (e.g., 1--289 in Appendix~\ref{app:continuous}).

\subsection{How Physical Feedback Changes the Next Action}
\label{app:physical-checks}

\begin{figure}[!ht]
  \centering
  \includegraphics[width=0.78\linewidth]{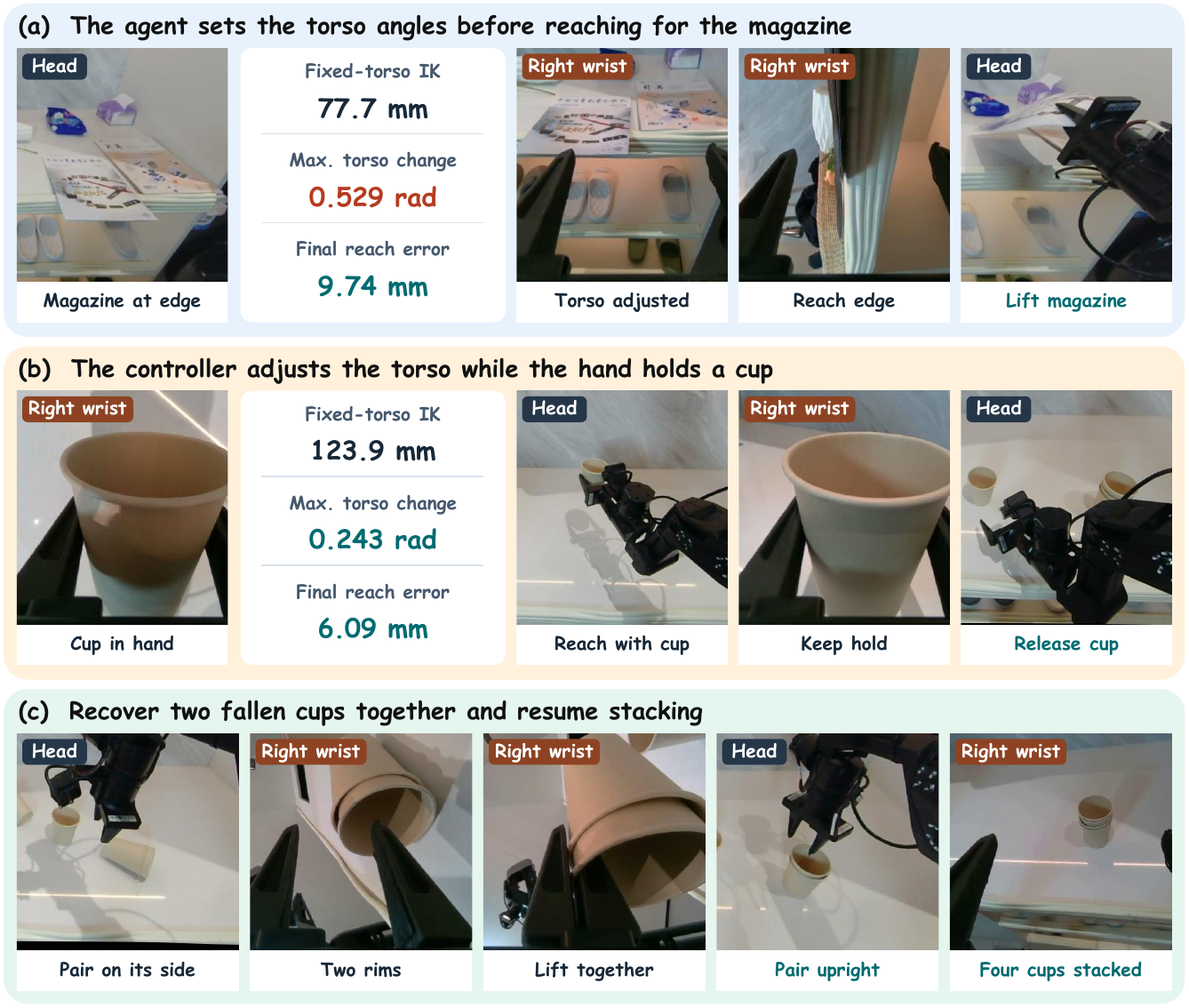}
  \vspace{-1.5mm}
  \caption{\textbf{Posture adaptation with unchanged hand targets and prior cup recovery.} (a,b)~The middle panels report the predicted fixed-torso IK position error, the largest proposed change in any torso joint, and the final reported reach error. (c)~Earlier in the same cup-stacking run, the robot rights two fallen cups together before resuming stacking.}
  \label{fig:real-posture}
\end{figure}

Whereas Fig.~\ref{fig:real-feedback}b shows a collision warning prompting revised hand targets, the two reaches in Fig.~\ref{fig:real-posture} keep the hand target fixed and adapt body posture via the local coupled-IK check in Section~\ref{sec:method-kinematics}. Without moving the robot or capturing new images, this check separates large torso changes requiring an explicit command from smaller changes within the 0.50\,rad cap handled automatically.

\vspace{-2mm}

\paragraph{Explicit versus automatic torso adaptation.}
In the magazine reach at the counter edge~(Fig.~\ref{fig:real-posture}a), fixed-torso IK predicts a 77.7\,mm residual, and the largest proposed torso change at tool call~92 is 0.529\,rad, exceeding the 0.50\,rad automatic assist cap. The agent therefore explicitly requests the three returned joint angles, $(-1.016, 2.173, 1.157)$\,rad, at tool call~93, re-queries the edge from the wrist camera, and reaches the original hand target at tool call~95 with a reported error of 9.74\,mm. In the cup-stacking run, after righting two fallen cups together and resuming stacking~(Fig.~\ref{fig:real-posture}c), the agent holds a cup whose fixed-torso reach has a 123.9\,mm predicted residual~(Fig.~\ref{fig:real-posture}b). Because the largest proposed change at tool call~128 is 0.243\,rad (within the 0.50\,rad cap), the agent enables automatic torso assistance at tool call~129 and increases orientation slack from 0.12 to 0.13\,rad; the controller applies the proposed angles while keeping the cup held and reports a final position error of 6.09\,mm.

\begin{figure}[!ht]
  \centering
  \includegraphics[width=0.92\linewidth]{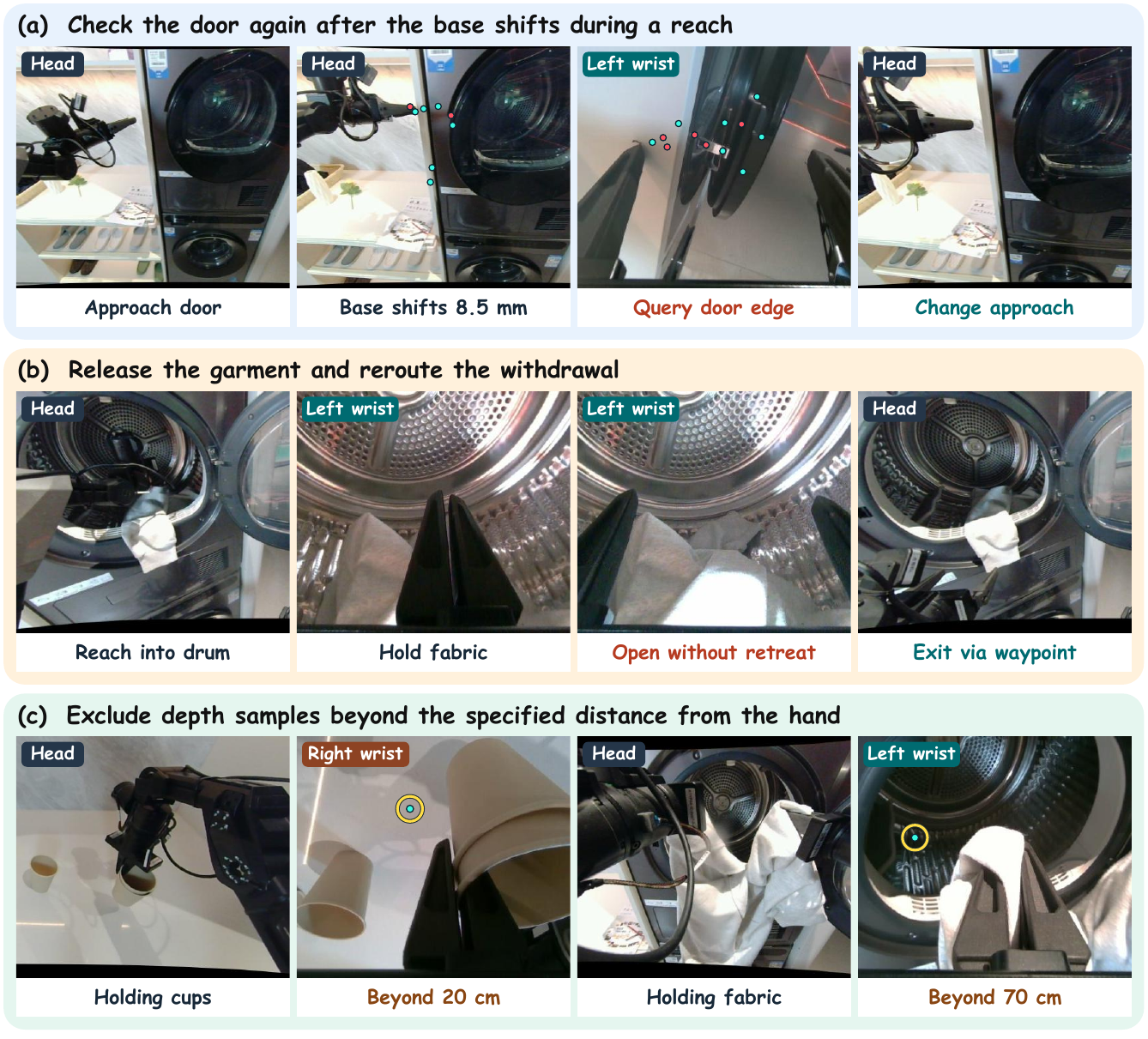}
  \vspace{-1mm}
  \caption{\textbf{Execution safeguards and depth-bound filtering on hardware.} (a)~At the washer door, the arm reaches its target while the controller receipt reports 8.5\,mm of base drift; the agent re-queries the door edge from the left wrist and head (cyan: valid depth; red: invalid depth) before revising its approach. (b)~In a separate run inside the drum, the controller opens the gripper and skips a requested 108\,mm retreat that would lower the hand, allowing the agent to exit via a waypoint. (c)~Yellow circles mark sensor-valid depth samples excluded by the model-specified hand-to-object distance bound.}
  \label{fig:real-safeguards}
\end{figure}

\clearpage
\paragraph{Rechecking after base drift, safe drum withdrawal, and depth-bound filtering.}
Physical deployment also tests how local safeguards interact with onboard geometry queries in tight spaces~(Fig.~\ref{fig:real-safeguards}). Because all coordinates are defined in the instantaneous \texttt{robot\_base} frame without a persistent map, even small chassis motion invalidates prior local coordinates, while narrow enclosures constrain post-release withdrawal and introduce valid background depth returns behind held objects.

\paragraph{How local guards prevent silent errors.}
In Fig.~\ref{fig:real-safeguards}a, at tool call~149, the arm reaches its target near the washer door while the controller receipt automatically reports 8.5\,mm of base drift and prompts re-localization. Because prior coordinates are tied to the instantaneous \texttt{robot\_base} frame, the agent queries the door edge from the left wrist and head at tool calls~150 and~151, then revises its approach at tool call~152. Inside the drum~(Fig.~\ref{fig:real-safeguards}b), the requested 108\,mm retreat would lower the hand, so the controller applies the conditional release rule from Section~\ref{sec:method-continuity} and Table~\ref{tab:config-mapping}: it opens the gripper cleanly, skips the automatic retreat, and lets the agent plan its exit through an intermediate waypoint. Finally, in Fig.~\ref{fig:real-safeguards}c, all depth readings in the two circled regions are valid, but they lie farther from the hand than the explicit \texttt{held\_length\_m} bounds passed by the agent to \texttt{locate} (0.20\,m for the cups and 0.70\,m for the garment); the interface excludes these out-of-range samples when estimating held-object coordinates.

\clearpage
\subsection{Active Observation and Local Recovery}
\label{app:local-actions}

\paragraph{Seeing the stem past the leaves.}
Figure~\ref{fig:real-feedback}a shows the right hand holding the flower as the left wrist rises. From the right wrist, leaves fill most of the frame and none of the five queried pixels at tool call~34 returns valid depth. Raising the free left wrist brings both the stem tip and vase opening into a shared view while the controller's inactive-arm hold~(Eq.~\ref{eq:continuity}) keeps the right grasp intact, enabling left-wrist depth queries to guide right-hand alignment.

\paragraph{Opposite-wrist queries across runs.}
Across 18 multi-view R1 Lite runs, 199 \texttt{locate} calls specify which hand holds the object. Of these, 40 calls across nine runs query the opposite (non-holding) wrist camera, and all 40 return at least one valid depth sample. A partly overlapping set of 12 calls across five runs compares both wrists on the same snapshot.

\begin{figure}[!ht]
  \centering
  \includegraphics[width=0.95\linewidth]{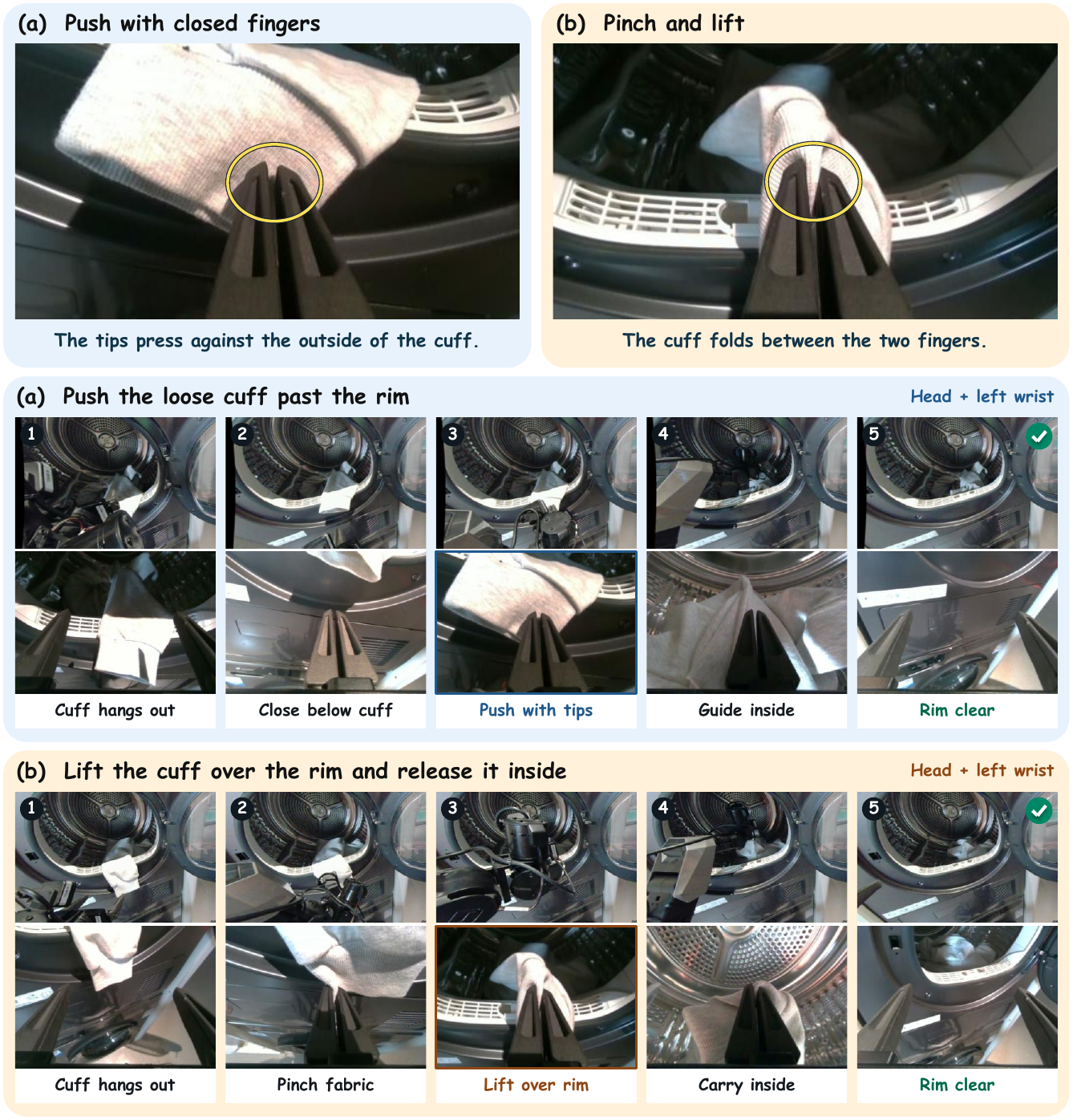}
  \vspace{-1mm}
  \caption{\textbf{Two local cloth-recovery strategies: push versus pinch.} (a)~The closed fingertips press against the outside of the cuff. (b)~The cuff folds between the fingers as the gripper lifts it over the rim. Top panels enlarge the third column of each sequence below, with contact circled in yellow; each column pairs simultaneous head and left wrist views.}
  \label{fig:real-cuffs}
\end{figure}

\clearpage
\paragraph{Two ways to tuck a loose cuff.}
After the hand withdraws from the drum in Fig.~\ref{fig:real-safeguards}b, a shirt cuff remains draped over the rim. That moment starts the lower sequence in Fig.~\ref{fig:real-cuffs}b, while Fig.~\ref{fig:real-cuffs}a shows a separate run encountering the same hanging cuff. Without task-specific cloth primitives, the frozen model resolves the leftover fabric using two different contact actions that differ in where the fingers close relative to the cuff.

\paragraph{Execution trace.}
In Fig.~\ref{fig:real-cuffs}a, the fingers close below the cuff at tool call~95 and stay closed as the left hand pushes the fabric into the drum across tool calls~97--99. In Fig.~\ref{fig:real-cuffs}b, the left hand pinches the cuff at tool call~143, lifts it over the rim at tool call~144, and releases it inside at tool call~147. In both runs, the drum rim is clear after the left hand withdraws.

\clearpage
\subsection{Continuous Household Run}
\label{app:continuous}

\begin{figure}[!ht]
  \centering
  \includegraphics[width=0.97\linewidth]{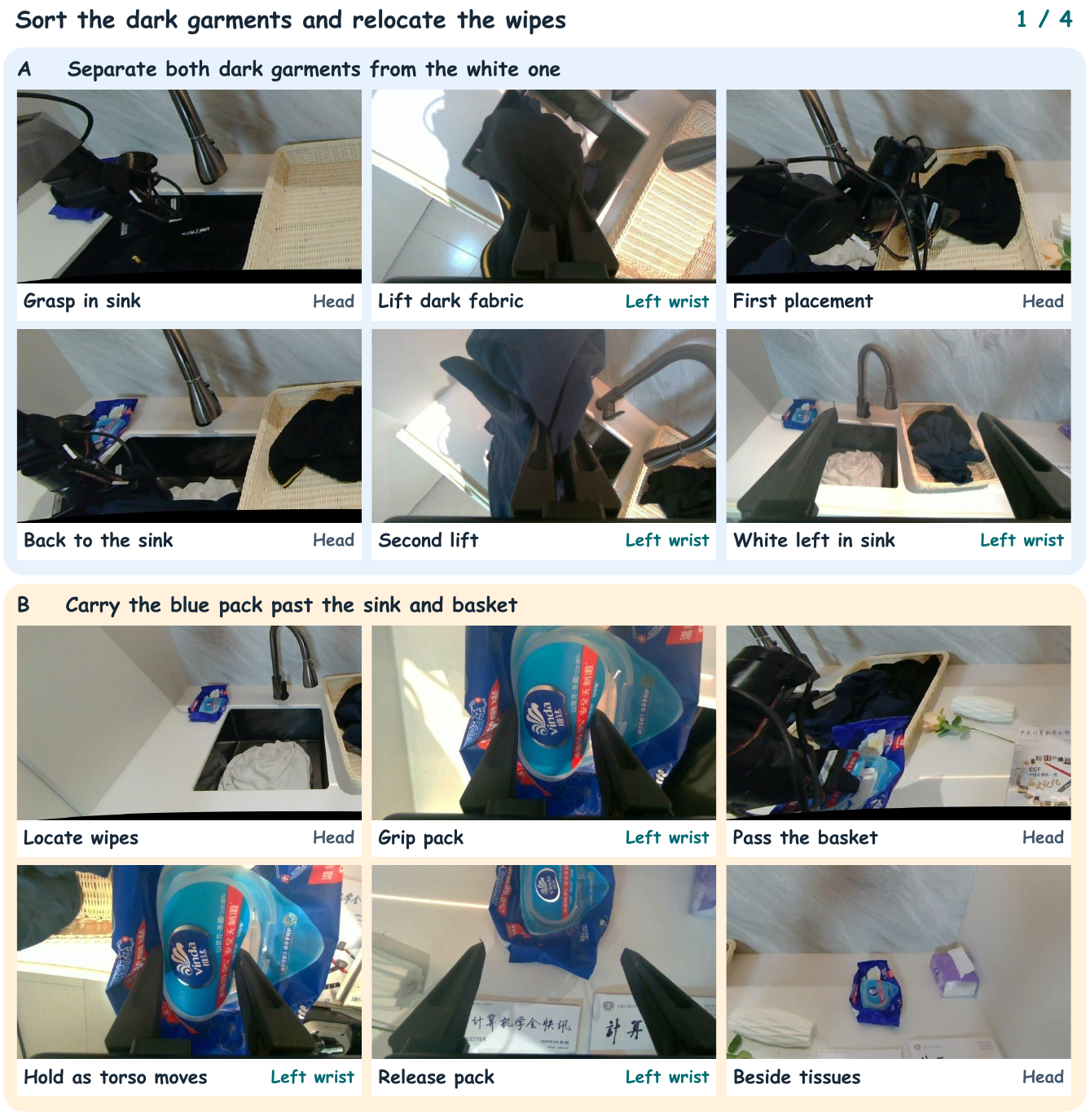}
  \caption{\textbf{Part 1 of 4. Sorting and transport.} (A)~The robot moves two dark garments to the basket in separate grasps, leaving the white garment in the sink. (B)~It carries the blue pack of wipes across the sink, maintains its grasp during torso adjustment, and sets the pack beside the purple tissues.}
  \label{fig:real-run1}
\end{figure}

\begin{figure}[!ht]
  \centering
  \includegraphics[width=\linewidth]{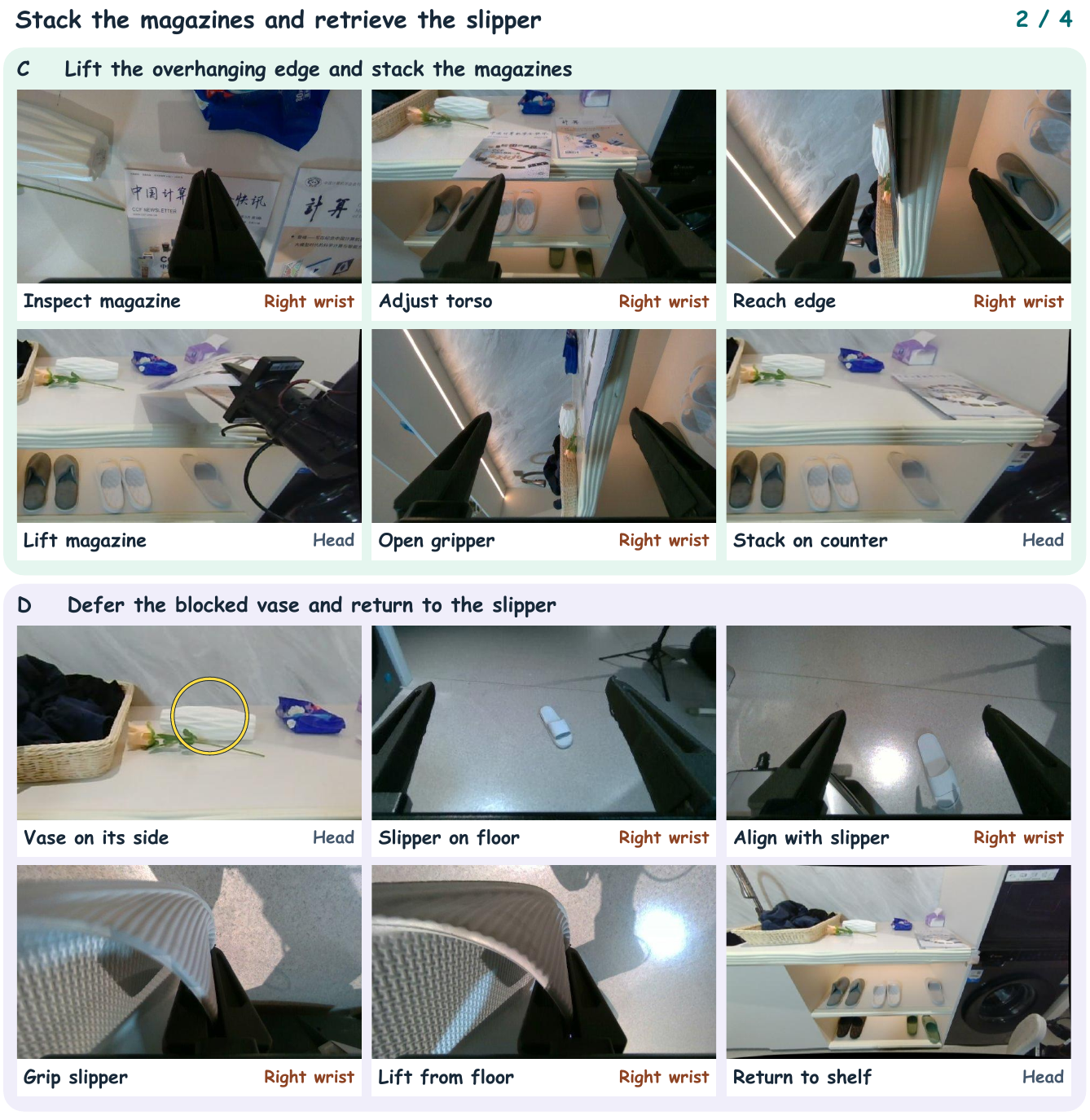}
  \caption{\textbf{Part 2 of 4. A change of plan.} (C)~The reach in Fig.~\ref{fig:real-posture}a lets the right hand lift the overhanging magazine and stack it on the other one. (D)~The vase lies on its side beside the basket (yellow circle); because the prompt forbids moving the vase, the agent defers flower insertion and retrieves the slipper instead.}
  \label{fig:real-run2}
\end{figure}

\begin{figure}[!ht]
  \centering
  \includegraphics[width=\linewidth]{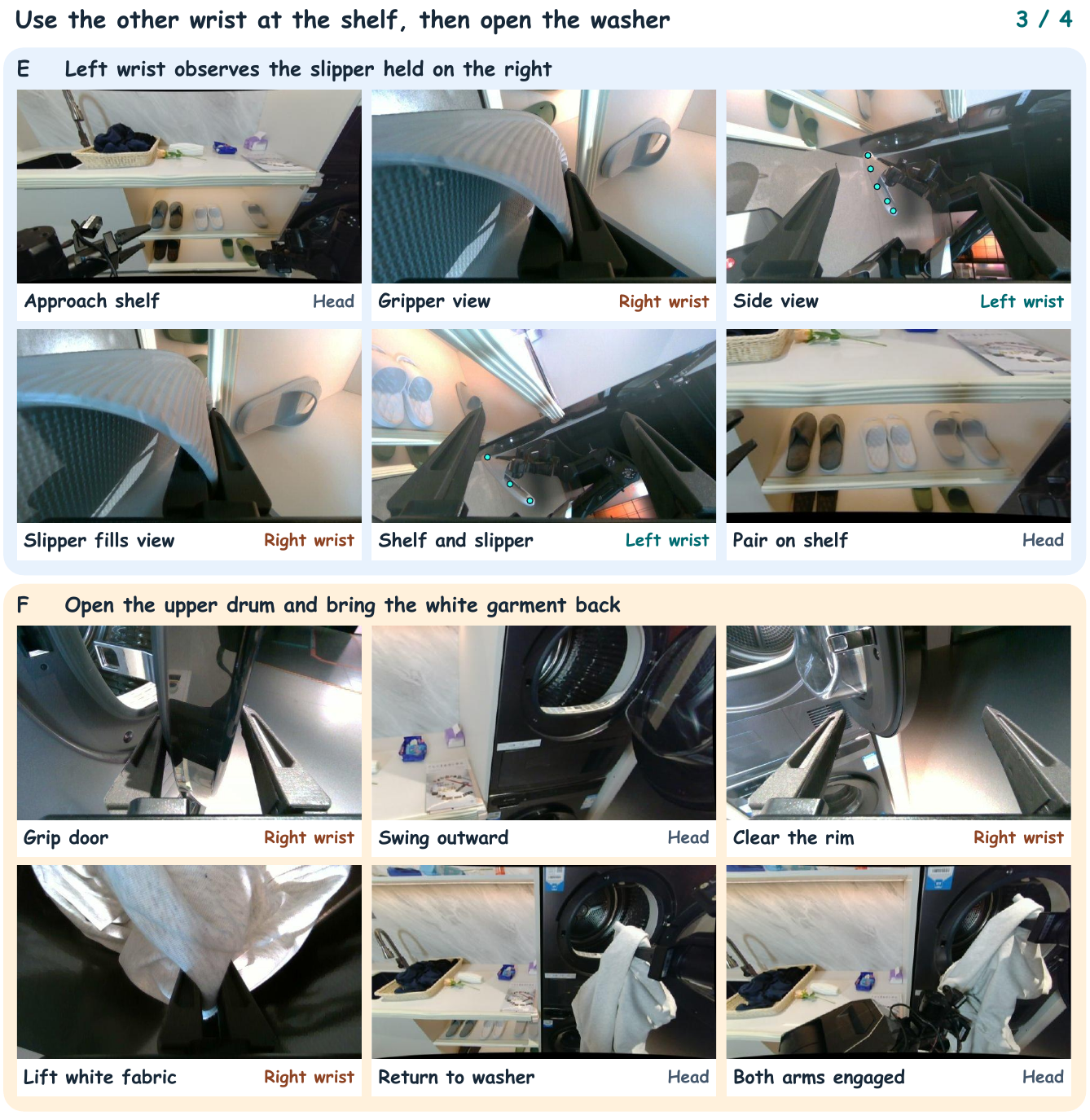}
  \caption{\textbf{Part 3 of 4. From the shelf to the washer.} (E)~As the right hand approaches the shelf, the slipper fills much of the right wrist image while the left wrist views the slipper and shelf together. Cyan dots mark valid depth samples from queries at tool calls~168 and~174. (F)~The robot shelves the slipper, opens the upper washer, and returns for the white garment left in the sink in Fig.~\ref{fig:real-run1}A.}
  \label{fig:real-run3}
\end{figure}

\begin{figure}[!ht]
  \centering
  \includegraphics[width=\linewidth]{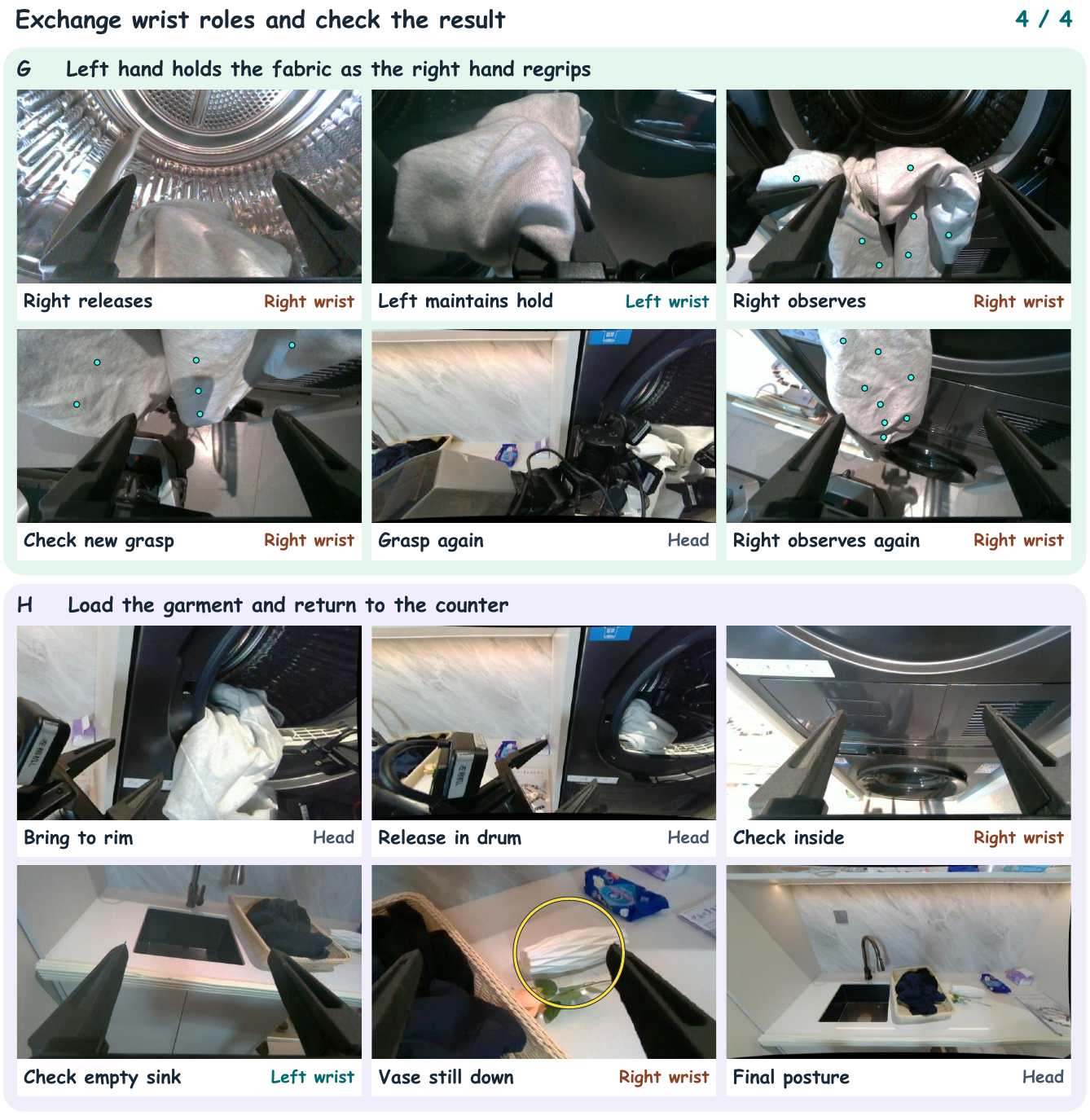}
  \caption{\textbf{Part 4 of 4. Loading the garment and checking the result.} (G)~The left hand keeps its grasp as the right hand releases to inspect and regrasp. At tool calls~249, 252, and~261, the agent queries the right wrist with the left hand identified as the holder; cyan dots mark valid depth samples. (H)~The robot loads the garment, checks inside the drum, and returns to the sink. The vase from Fig.~\ref{fig:real-run2}D remains untouched on its side beside the basket (yellow circle).}
  \label{fig:real-run4}
\end{figure}

Whereas Appendices~\ref{app:physical-checks} and~\ref{app:local-actions} isolate individual grounding and recovery mechanisms, Figs.~\ref{fig:real-run1}--\ref{fig:real-run4} follow one uninterrupted household run on Galaxea R1 Lite (63\,min 38\,s, 289 tool calls) covering six objectives: moving two dark garments from the sink to the basket, relocating the blue pack of wipes beside the purple tissues, stacking the magazines, inserting the flower into the vase (with an explicit instruction not to move the vase), placing the floor slipper on the shelf, and loading the white garment into the upper washer.

\clearpage

\paragraph{Clearing the washer approach.}
At tool call~121, the agent identifies the slipper on the floor as an obstacle to opening the washer door and backing away. Returning the slipper to the shelf therefore satisfies one objective while clearing access to the washer. The successful flower insertion shown in Fig.~\ref{fig:real-feedback}a comes from a separate run.

\clearpage

\paragraph{Opposite-wrist placement and transition to bimanual loading.}
The first three views in (E) share a single snapshot: the head camera shows the shelf layout, the right wrist shows the grasp, and the left wrist shows the clearance beside the slipper, echoing the opposite-wrist sensing analyzed in Appendix~\ref{app:local-actions}. After opening the upper drum and retrieving the white garment, the two hands exchange holding and observing roles at the washer~(Fig.~\ref{fig:real-run4}G).

\clearpage

\paragraph{Final outcome.}
The final report records five of six objectives as complete: both dark garments are in the basket, the wipes and magazines are in place, the slipper is on the shelf, and the white garment is loaded in the washer. Flower insertion remains unfinished because the vase lay on its side throughout the run and the task prompt explicitly forbade moving it.

\end{document}